%% file: main.tex
\documentclass[10pt,twocolumn,letterpaper]{article}

\usepackage[T1]{fontenc}
\usepackage[pagenumbers]{cvpr}

\input{preamble}

\usepackage{stfloats}

\definecolor{cvprblue}{rgb}{0.21,0.49,0.74}
\usepackage[
    pagebackref,
    breaklinks,
    colorlinks,
    allcolors=cvprblue
]{hyperref}

\def\confName{CVPR}
\def\confYear{2027}

\title{
    Focus then Discriminate: Discrepancy-Guided Visual Refinement
    for Multi-modal Vehicle Re-Identification
}

\author{%
    \parbox[t]{0.98\textwidth}{%
        \centering\normalfont
        {\fontsize{11}{13}\selectfont\textbf{Changwei~Peng\textsuperscript{1,\textdagger}, Tong~Ding\textsuperscript{1,\textdagger},
        Guangyu~Huo\textsuperscript{2}, Yongxiang~Li\textsuperscript{3},
        Xu~Wang\textsuperscript{4}, Yuan~Sun\textsuperscript{5}, Chao~Su\textsuperscript{4,*}}}\\[4pt]
        {\small
        \textsuperscript{1}School of Software, Sichuan University\\
        \textsuperscript{2}Beijing Key Laboratory of Multimodal Cognitive Computing and Intelligent Software Technology,\\
        Beijing Institute of Artificial Intelligence, School of Artificial Intelligence,\\
        Beijing University of Technology\\
        \textsuperscript{3}School of Computing and Artificial Intelligence, Southwest Jiaotong University\\
        \textsuperscript{4}School of Computer Science, Sichuan University\\
        \textsuperscript{5}National Key Laboratory of Fundamental Algorithms and Models for Engineering Simulation, Sichuan University}%
    }%
}

\begin{document}

\maketitle
\begingroup
\renewcommand{\thefootnote}{\fnsymbol{footnote}}
\footnotetext[2]{Equal contribution.}
\footnotetext[1]{Corresponding author.}
\endgroup
\raggedbottom

\input{sections/abstract}
\input{sections/introduction}
\input{sections/related_work}
\input{sections/method}
\input{sections/experiments}
\input{sections/conclusion}

\FloatBarrier

\clearpage

{
    \small
    \bibliographystyle{ieeenat_fullname}
    \bibliography{main}
}

\input{supplementary/X_suppl}

\end{document}

%% file: preamble.tex
\usepackage{tabularx,multirow,colortbl,placeins,float}

%% file: sections/abstract.tex
\begin{abstract}
Multi-modal vehicle re-identification aims to integrate complementary information from different modalities to retrieve images of the same vehicle. Although existing methods use vehicle descriptions generated from predefined attribute templates to focus model attention on vehicle foregrounds, they do not adequately account for the substantial overlap among template-based descriptions of different vehicle identities. Such overlap may bias models toward learning foreground visual features shared across identities, leading them to overlook the discriminative details essential for identifying individual vehicles. To address this issue, we propose Discrepancy-Guided Visual Refinement (DGVR), a framework comprising two synergistic modules. Foreground-Guided Feature Refinement (FGFR) combines foreground and background descriptions generated by vision–language models to localize vehicle regions and refine global visual representations by suppressing background interference and enhancing foreground information.
Discrepancy-Guided Detail Learning (DGDL) exploits discrepancies between visual and sentence-level attention distributions over vehicle foregrounds to enhance identity-discriminative visual details insufficiently emphasized by template-based descriptions.
Experiments on three multi-modal benchmarks show that DGVR achieves competitive retrieval performance compared with existing methods.
\end{abstract}

%% file: sections/introduction.tex
\section{Introduction}
\label{sec:intro}

\begin{figure}[t]
    \centering
    \includegraphics[width=\linewidth]{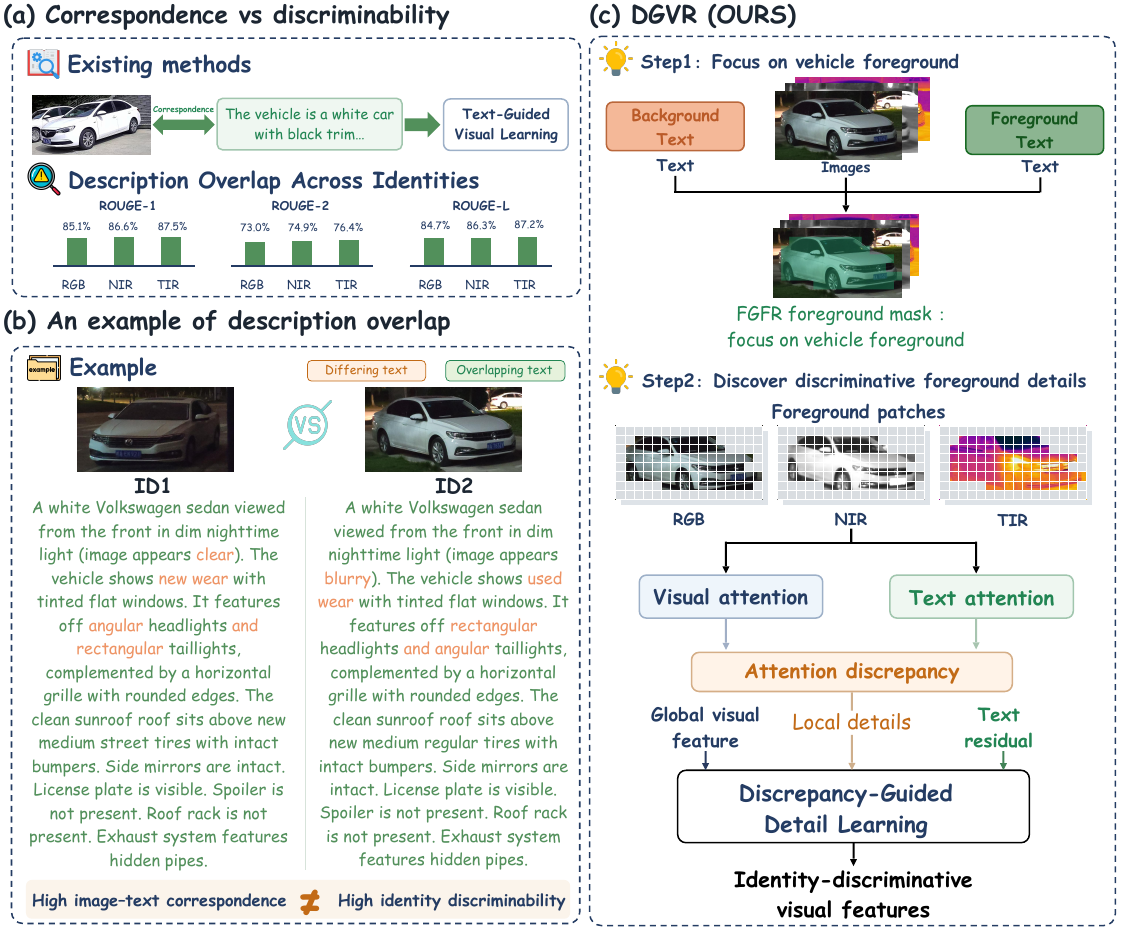}
    \caption{Motivation and overview of DGVR. (a) High image--text correspondence does not guarantee identity discriminability, as template-based descriptions can share many attributes across vehicle identities. (b) Example of description overlap across two vehicle identities. (c) DGVR focuses on vehicle foregrounds and enhances discriminative visual details through attention discrepancy and residual fusion.}
    \label{fig:intro}
\end{figure}

Vehicle re-identification~\cite{Liu_2016_CVPR,ZHENG2023101901} aims to retrieve images of the same vehicle across camera views. Single-modal methods~\cite{Liu_2016_CVPR,8578777,8653852,9495181} primarily learn vehicle appearance features from RGB images, which can provide less reliable appearance cues under poor illumination. To alleviate this limitation, multi-modal vehicle re-identification methods~\cite{li2020multi,10159551,ZHENG2023101901,zheng2024facenet} integrate complementary information from RGB, near-infrared (NIR), and thermal infrared (TIR) images to learn more comprehensive and robust vehicle identity representations in complex environments. Recently, some methods have used vehicle descriptions to guide models toward relevant visual features in foreground regions. For example, IDEA~\cite{wang2025idea} uses vehicle descriptions generated from predefined attribute templates to guide visual feature encoding. NEXT~\cite{li2026next} uses such descriptions to guide local feature sampling. However, these text-guided approaches do not fully account for the overlap among template-based descriptions across vehicle identities. Figure~\ref{fig:intro}(a) shows mean ROUGE-1, ROUGE-2, and ROUGE-L F1 scores~\cite{lin-2004-rouge} for pairs of NEXT descriptions~\cite{li2026next} from different vehicle identities in the MSVR310~\cite{ZHENG2023101901} test set. We form pairs within each modality and observe substantial overlap in all three. This overlap is exemplified by the shared template-based wording in the two descriptions shown in Figure~\ref{fig:intro}(b). Such description overlap may bias models toward learning visual features shared across identities, leading them to overlook local details essential for identifying individual vehicles and potentially yielding less discriminative representations.

To address this issue, we propose Discrepancy-Guided Visual Refinement (DGVR), a framework for multi-modal vehicle re-identification illustrated in Fig.~\ref{fig:intro}(c). DGVR focuses on vehicle foregrounds and learns discriminative details beyond shared descriptions. Foreground-Guided Feature Refinement (FGFR) uses foreground and background text with Otsu's method to localize vehicle regions and refine global visual representations by suppressing background interference and enhancing foreground information. Discrepancy-Guided Detail Learning (DGDL) incorporates foreground text through residual fusion and uses discrepancies between visual and sentence-level attention within the foreground to enhance complementary visual details, with identity prototype supervision encouraging these details to be discriminative across vehicle identities. By focusing on vehicle foregrounds and enhancing details insufficiently captured by shared descriptions, DGVR learns identity-discriminative visual representations. The contributions of our work are summarized as follows:
\begin{itemize}
    \item The proposed Discrepancy-Guided Visual Refinement (DGVR) framework combines vehicle foreground localization with local discriminative feature learning to better capture and represent identity-discriminative foreground information for multi-modal vehicle re-identification.
    \item Foreground-Guided Feature Refinement (FGFR) uses image--text similarity differences and Otsu's method for foreground localization, then aggregates regional features to enhance foreground information and suppress background interference.
    \item We design a Discrepancy-Guided Detail Learning (DGDL) module that mitigates learning bias toward visual features shared across identities by using image--text attention differences to learn discriminative visual features under identity-prototype supervision.
    \item Extensive experiments on three multi-modal vehicle re-identification benchmarks demonstrate the effectiveness of the proposed method.
\end{itemize}

%% file: sections/related_work.tex
\section{Related Work}
\label{sec:related_work}

\subsection{Multi-modal Vehicle Re-Identification}

Multi-modal vehicle re-identification (ReID) combines RGB, near-infrared (NIR), and thermal infrared (TIR) images to identify vehicles across cameras under varying illumination. Early methods exploit complementary spectral information through multi-stream networks and graph-based fusion~\cite{li2020multi,10159551}. To improve robustness to modality degradation, FACENet~\cite{zheng2024facenet} uses thermal cues to compensate for glare in RGB and NIR images. DCG-ReID~\cite{DCG} further considers modality quality when selecting feature fusion strategies. To better capture vehicle foreground features, recent studies also seek to reduce background interference. PRISM~\cite{11623400} and STMI~\cite{xu2026stmi} leverage segmentation priors to guide token pruning and feature modulation, respectively. Text-guided methods have improved multi-modal vehicle ReID by introducing vehicle descriptions as semantic guidance. IDEA~\cite{wang2025idea} uses descriptions generated from predefined attribute templates to guide visual feature encoding, while NEXT~\cite{li2026next} uses such descriptions to guide expert-specific feature sampling.

However, descriptions generated from attribute templates may overlap across vehicle identities. Such overlap may encourage models to emphasize shared foreground attributes while overlooking distinctive local details. This may weaken the discriminability of visual representations and limit vehicle ReID performance.

\subsection{Vision--Language Learning in Re-Identification}

Vision--language learning plays an important role in multi-modal applications and has been explored in both cross-modal and multi-modal ReID. In cross-modal ReID, Text-to-Image ReID retrieves matching images using textual queries. IRRA~\cite{Jiang_2023_CVPR} models local image--text relations and aligns global representations.
To improve generalization across datasets, Tan et al.~\cite{tan2024harnessing} use multi-modal large language models to generate training descriptions. They vary caption templates to reduce overfitting to recurring sentence patterns in text-to-image person ReID.

In contrast, multi-modal vehicle ReID combines complementary information from multiple modalities to learn discriminative representations for vehicle matching. Vision--language models such as CLIP~\cite{radford2021learning} support the incorporation of textual guidance by learning transferable image--text representations through contrastive pretraining. Building on CLIP, CLIP-ReID~\cite{li2023clip} learns identity-specific text prompts to supervise visual feature learning. Recent studies further explore how textual semantics can refine visual representations. Zhou et al.~\cite{11631750} incorporate textual semantics into visual tokens and use soft masks and global context to support local cross-modal interactions. 
CCL~\cite{su2026correspondence} adapts text-guided feature refinement to estimated image–text correspondence difficulty and uses self-paced loss weighting to emphasize easier pairs early in training.

However, these methods do not fully account for description overlap across vehicle identities. To address this limitation, DGVR combines foreground feature refinement with discrepancy-guided detail learning to enhance identity-discriminative visual representations, reducing reliance on shared descriptive attributes and emphasizing local details that distinguish visually similar vehicles.

%% file: sections/method.tex
\section{Method}
\label{sec:method}

\begin{figure*}[!t]
    \centering
    \includegraphics[width=\textwidth]{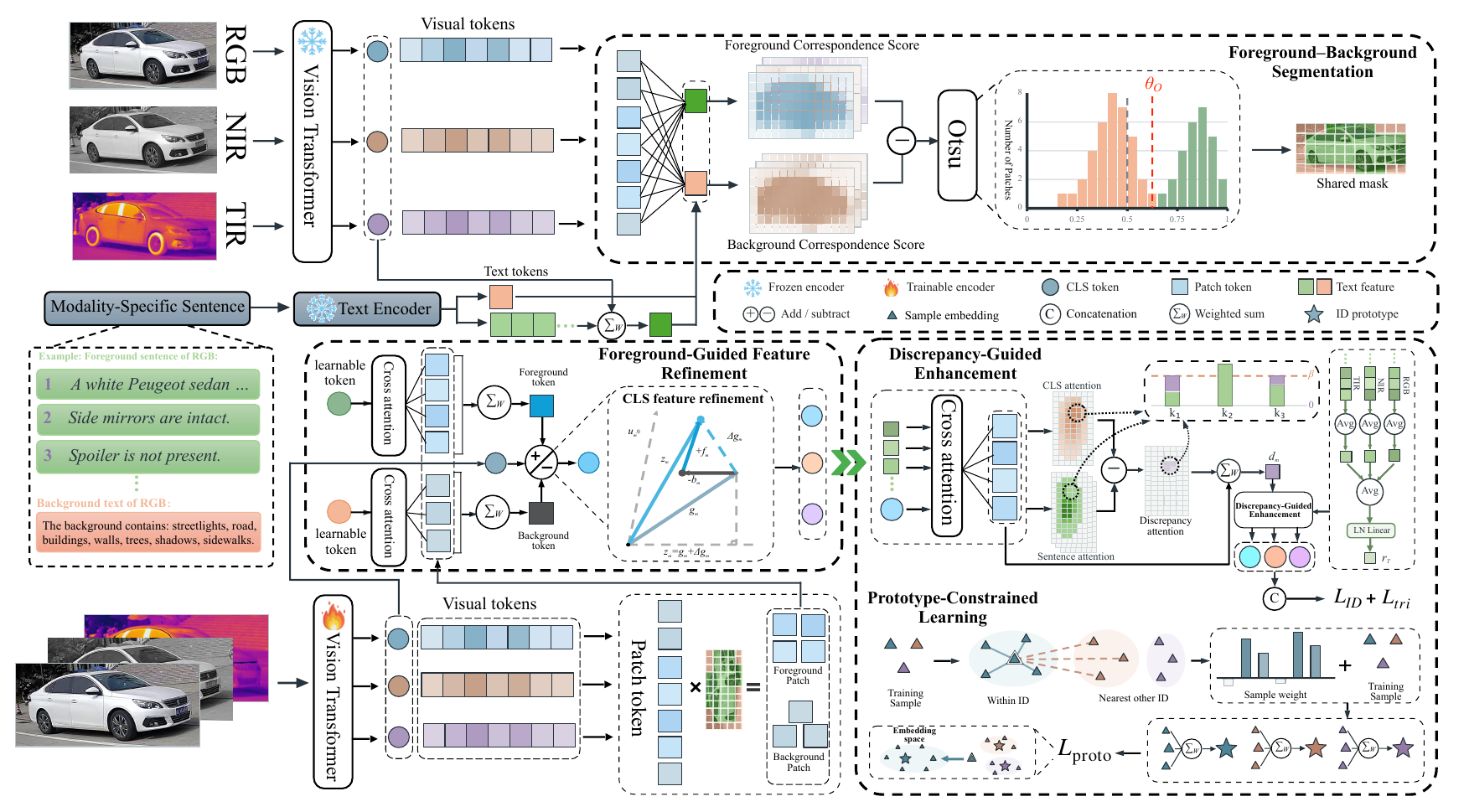}
    \caption{Overview of DGVR. FGFR localizes vehicle regions and refines the global visual representations by suppressing background interference and enhancing foreground information, while DGDL enhances discriminative foreground details through attention discrepancy and residual fusion under identity prototype supervision.}
    \label{fig:framework}
    
\end{figure*}

This section presents the proposed Discrepancy-Guided Visual Refinement (DGVR) framework. As illustrated in Fig.~\ref{fig:framework}, DGVR comprises two modules: Foreground-Guided Feature Refinement (FGFR) and Discrepancy-Guided Detail Learning (DGDL). 

\subsection{Foreground-Guided Feature Refinement}
\label{sec:fgfr}

To reduce background interference, FGFR localizes vehicle foregrounds and separately aggregates foreground and background features to refine global visual representation.

\noindent\textbf{Semantic Contrastive Localization.} To distinguish vehicle regions from their surroundings, we propose Semantic Contrastive Localization (SCL), which compares local visual features with foreground and background text features. Specifically, let $R$, $N$, and $T$ denote the RGB, NIR, and TIR modalities, respectively. For each modality $m\in\mathcal{M}=\{R,N,T\}$, a frozen visual encoder maps the image $I_m$ to a global class token $\widetilde{\mathbf{f}}_m\in\mathbb{R}^D$, where $D$ is the embedding dimension. To obtain local features that better represent their corresponding image regions, FGFR adopts the correlative self-attention (CSA) mechanism of SCLIP~\cite{wang2024sclip}, yielding the patch tokens $\widetilde{\mathbf{f}}_{m,r}\in\mathbb{R}^D$ for the $r$-th patch, where $r\in\{1,\ldots,N_p\}$ and $N_p$ is the number of patches. The vehicle description of $I_m$ is divided into $K_m$ sentences, each encoded by the frozen CLIP text encoder $E_T$. Applying unit-length normalization $\mathcal{N}(\cdot)$ to the encoded features yields the sentence feature $\mathbf{t}_{m,k}\in\mathbb{R}^D$ for the $k$-th sentence, where $k\in\{1,\ldots,K_m\}$.
    
To derive a semantic representation of the overall vehicle description of \(I_m\), we assign weights to the sentences according to their cosine similarities with the global class token \(\widetilde{\mathbf{f}}_m\). Let \(\operatorname{sim}(\cdot,\cdot)\) denote cosine similarity and \(\tau_T>0\) be a temperature parameter. We apply softmax across sentences to obtain the relevance weights:
\begin{equation}
\label{eq:sentence_weights}
\pi_{m,k} =
\frac{\exp[\operatorname{sim}(\widetilde{\mathbf{f}}_m,\mathbf{t}_{m,k})/\tau_T]}
{\sum_{j=1}^{K_m}\exp[\operatorname{sim}(\widetilde{\mathbf{f}}_m,\mathbf{t}_{m,j})/\tau_T]}.
\end{equation}
The foreground text feature \(\mathbf{t}_m^{\mathrm{fg}}\in\mathbb{R}^D\) is then obtained by weighted aggregation and normalization:
\begin{equation}
\label{eq:foreground_text}
\mathbf{t}_m^{\mathrm{fg}} = \mathcal{N}\left(
\sum_{k=1}^{K_m}\pi_{m,k}\mathbf{t}_{m,k}
\right).
\end{equation}
We identify the background attributes in \(I_m\) using a vision–language model and organize them into an image-specific background description \(b_m\) following a predefined template. We encode \(b_m\) with the frozen text encoder \(E_T\) and apply unit-length normalization to obtain the background text feature \(\mathbf{t}_m^{\mathrm{bg}}\):
\begin{equation}
\label{eq:background_text}
\mathbf{t}_m^{\mathrm{bg}} = \mathcal{N}\left(E_T(b_m)\right).
\end{equation}
To better highlight foreground–background semantic differences at the patch level, we compute the difference between each patch’s cosine similarities to the corresponding foreground and background text features. We then average these differences across the three modalities at the same spatial location to obtain the score \(\delta_r\):
\begin{equation}
\label{eq:matching_difference}
\delta_r = \frac{1}{3} \sum_{m\in\mathcal{M}} \left[ \operatorname{sim}\left( \widetilde{\mathbf{f}}_{m,r}, \mathbf{t}_m^{\mathrm{fg}} \right) - \operatorname{sim}\left( \widetilde{\mathbf{f}}_{m,r}, \mathbf{t}_m^{\mathrm{bg}} \right) \right].
\end{equation}
Calculating $\delta_r$ across all image patches produces a score distribution for each sample. Variations in vehicle coverage and background complexity lead to different score distributions across samples, limiting the applicability of a fixed segmentation threshold. We therefore use Otsu's method~\cite{4310076} to select a sample-specific segmentation threshold by maximizing the between-class variance of the low- and high-score groups. We derive this threshold selection criterion in Section~\ref{sec:supp_criterion} of the supplementary material.

We map \(\delta_r\) to \(\hat{\delta}_r=\sigma(\delta_r)\in(0,1)\),
where \(\sigma(\cdot)\) denotes the sigmoid function.
Let \(\mathcal{H}\subset(0,1)\) denote the set of candidate thresholds.
For each threshold \(\theta\in\mathcal{H}\), we divide the patches into a low-score group with \(\hat{\delta}_r<\theta\) and a high-score group with \(\hat{\delta}_r\geq\theta\).
The proportions of patches in the low- and high-score groups are denoted by
\(\omega_0(\theta)\) and \(\omega_1(\theta)\), respectively, with corresponding
mean scores \(\mu_0(\theta)\) and \(\mu_1(\theta)\).
Otsu's method selects the threshold \(\theta_{\mathrm Otsu}\) that maximizes
the between-class variance:
\begin{equation}
\label{eq:otsu_threshold}
\theta_{\mathrm{Otsu}} = \arg\max_{\theta\in\mathcal{H}} \ \omega_0(\theta)\omega_1(\theta) \left[\mu_0(\theta)-\mu_1(\theta)\right]^2.
\end{equation}
For each patch $r$, we define a binary foreground mask $M_r \in \{0,1\}$ as follows:
\begin{equation}
\label{eq:foreground_mask}
M_r =
\begin{cases}
1, & \delta_r \geq 0 \ \text{and}\ \sigma(\delta_r) \geq \theta_{\mathrm Otsu},\\
0, & \text{otherwise}.
\end{cases}
\end{equation}
The mask enables foreground and background features to be aggregated separately for global feature refinement.

\noindent\textbf{Global Feature Refinement.}
 To improve global feature discriminability, we propose Global Feature Refinement (GFR), which uses the mask obtained from SCL to refine the global visual representation. Specifically, we feed the input image $I_m$ into a trainable CLIP visual encoder to produce patch tokens $\mathbf{F}_m\in\mathbb{R}^{N_p\times D}$ and a class token $\mathbf{f}_m\in\mathbb{R}^D$. Here, the visual feature of the $r$-th patch in $\mathbf{F}_m$ is denoted by $\mathbf{f}_{m,r}\in\mathbb{R}^D$, where $r\in\{1,\ldots,N_p\}$. Using the resulting binary mask, we identify the foreground location set $\mathcal{F}_m$ and the background location set $\mathcal{B}_m=\{1,\ldots,N_p\}\setminus\mathcal{F}_m$ on the spatial feature grid.

For each modality, GFR uses two learnable queries $\mathbf{q}_m^{\mathrm{fg}}, \mathbf{q}_m^{\mathrm{bg}} \in \mathbb{R}^D$ for foreground and background aggregation, respectively. Visual patch tokens $\mathbf{f}_{m,r}$ from the corresponding regions serve as keys and values. Normalized attention weights are computed from the cosine similarities between queries and keys, with $\tau_A > 0$ as the temperature parameter. For nonempty regions, attention-weighted aggregation yields the foreground feature $\mathbf{v}_m^{\mathrm{fg}} \in \mathbb{R}^D$ and the background feature $\mathbf{v}_m^{\mathrm{bg}} \in \mathbb{R}^D$ as follows:

\begin{equation}
\label{eq:foreground_aggregation}
\mathbf{v}_m^{\mathrm{fg}} =
\sum_{r\in\mathcal{F}_m}
\frac{
\exp\left(\operatorname{sim}(\mathbf{q}_m^{\mathrm{fg}},\mathbf{f}_{m,r})/\tau_A\right)
}{
\sum_{u\in\mathcal{F}_m}
\exp\left(\operatorname{sim}(\mathbf{q}_m^{\mathrm{fg}},\mathbf{f}_{m,u})/\tau_A\right)
}
\mathbf{f}_{m,r}.
\end{equation}
\begin{equation}
\label{eq:background_aggregation}
\mathbf{v}_m^{\mathrm{bg}} =
\sum_{r\in\mathcal{B}_m}
\frac{
\exp\left(\operatorname{sim}(\mathbf{q}_m^{\mathrm{bg}},\mathbf{f}_{m,r})/\tau_A\right)
}{
\sum_{u\in\mathcal{B}_m}
\exp\left(\operatorname{sim}(\mathbf{q}_m^{\mathrm{bg}},\mathbf{f}_{m,u})/\tau_A\right)
}
\mathbf{f}_{m,r}.
\end{equation}
If either region is empty, its aggregated feature is defined as the zero vector. To enhance vehicle foreground information and suppress background interference, we refine the global visual representation using the aggregated foreground and background features. Specifically, we first project the aggregated foreground and background features using linear mappings $\mathbf{W}_{\mathrm{fg}}, \mathbf{W}_{\mathrm{bg}} \in \mathbb{R}^{D \times D}$ shared across modalities, and then normalize the projected features to obtain the foreground direction $\mathbf{u}_m^{\mathrm{fg}} = \mathcal{N}(\mathbf{W}_{\mathrm{fg}}\mathbf{v}_m^{\mathrm{fg}})$ and the background direction $\mathbf{u}_m^{\mathrm{bg}} = \mathcal{N}(\mathbf{W}_{\mathrm{bg}}\mathbf{v}_m^{\mathrm{bg}})$. Here, $\mathcal{N}$ denotes L2 normalization with $\mathcal{N}(\mathbf{0})=\mathbf{0}$, so a zero aggregated feature yields a zero refinement direction. Let $\gamma$ control the refinement strength and $\lVert\cdot\rVert_2$ denote the L2 norm. The refinement term for the class token, $\Delta\mathbf{f}_m\in\mathbb{R}^D$, is defined by
\begin{equation}
\label{eq:feature_refinement_delta}
\Delta\mathbf{f}_m =
\gamma \left[
\lVert\mathbf{f}_m\rVert_2\mathbf{u}_m^{\mathrm{fg}}
-
\max\left(
\mathbf{f}_m^\top\mathbf{u}_m^{\mathrm{bg}},0
\right)\mathbf{u}_m^{\mathrm{bg}}
\right].
\end{equation}
The first term adds a component along the foreground direction, while the second reduces the positive projection onto the background direction. We then add $\Delta\mathbf{f}_m$ to the class token and rescale the result to its original norm.
\begin{equation}
\label{eq:refined_cls}
\mathbf{f}'_m =
\lVert\mathbf{f}_m\rVert_2
\mathcal{N}\left(\mathbf{f}_m+\Delta\mathbf{f}_m\right).
\end{equation}
The refined feature $\mathbf{f}'_m$ and the foreground set $\mathcal{F}_m$ are then used as inputs to DGDL.

\subsection{Discrepancy-Guided Detail Learning}
\label{sec:dgdl}

DGDL mitigates the learning bias induced by shared template-based descriptions through text residual fusion and attention discrepancies within foreground regions. These discrepancies highlight local details insufficiently emphasized by template-based descriptions. Identity prototype supervision encourages the enhanced representations to distinguish vehicle identities.

\noindent\textbf{Discrepancy-Guided Enhancement.} To enrich the global class token with textual semantics and complementary local details, we propose Discrepancy-Guided Enhancement (DGE). Specifically, we average the sentence features within each modality and then aggregate the resulting features across the three modalities of the same sample with equal weights, obtaining a shared textual representation. We then apply layer normalization $\operatorname{LN}(\cdot)$~\cite{Ba2016} to the shared text representation. A learnable linear layer with weight $\mathbf{W}_T\in\mathbb{R}^{D\times D}$ and bias $\mathbf{b}_T\in\mathbb{R}^D$ then produces a text residual $\mathbf{r}_T\in\mathbb{R}^D$ shared across modalities:
\begin{equation}
\label{eq:shared_text_residual}
\mathbf{r}_T = \mathbf{W}_T \operatorname{LN}\left( \frac{1}{3} \sum_{m\in\mathcal{M}} \frac{1}{K_m} \sum_{k=1}^{K_m}\mathbf{t}_{m,k} \right) + \mathbf{b}_T.
\end{equation}
To capture foreground details that textual descriptions may overlook, we use the refined class token $\mathbf{f}'_m$ and each sentence feature $\mathbf{t}_{m,k}$ as queries, with foreground patch tokens $\mathbf{f}_{m,r}$ as keys and values. For a nonempty foreground set $\mathcal{F}_m$, the corresponding visual and sentence attention weights are normalized over this set using a shared temperature $\tau_B$:
\begin{equation}
\label{eq:visual_attention}
\beta_{m,r} =
\frac{
\exp\left(\operatorname{sim}(\mathbf{f}'_m,\mathbf{f}_{m,r})/\tau_B\right)
}{
\sum_{u\in\mathcal{F}_m}
\exp\left(\operatorname{sim}(\mathbf{f}'_m,\mathbf{f}_{m,u})/\tau_B\right)
}.
\end{equation}
\begin{equation}
\label{eq:text_attention}
\alpha_{m,k,r} =
\frac{
\exp\left(\operatorname{sim}(\mathbf{t}_{m,k},\mathbf{f}_{m,r})/\tau_B\right)
}{
\sum_{u\in\mathcal{F}_m}
\exp\left(\operatorname{sim}(\mathbf{t}_{m,k},\mathbf{f}_{m,u})/\tau_B\right)
}.
\end{equation}
Here, $r,u\in\mathcal{F}_m$ index foreground locations. A positive attention gap $\beta_{m,r}-\alpha_{m,k,r}$ highlights patches receiving greater visual than sentence attention, which may contain discriminative details beyond the common attributes in template-based descriptions. We use these positive gaps to weight and aggregate foreground patch features, then average the resulting features across sentences to obtain the aggregated local feature $\mathbf{d}_m\in\mathbb{R}^D$:
\begin{equation}
\label{eq:local_detail_aggregation}
\mathbf{d}_m = \frac{1}{K_m} \sum_{k=1}^{K_m} \sum_{r\in\mathcal{F}_m} \max\left( \beta_{m,r}-\alpha_{m,k,r},0 \right) \mathbf{f}_{m,r}.
\end{equation}
We obtain channel-wise modulation coefficients from \(\mathbf{d}_m\) using a bias-free linear mapping \(\mathbf{W}_V\in\mathbb{R}^{D\times D}\) shared across modalities, followed by an element-wise \(\tanh\) function. Combining this modulation with the shared text residual \(\mathbf{r}_T\) yields the enhanced representation \(\mathbf{f}''_m\in\mathbb{R}^D\):
\begin{equation}
\label{eq:enhanced_representation}
\mathbf{f}''_m = \mathbf{f}'_m + \mathbf{f}'_m\odot\tanh\left(\mathbf{W}_V\mathbf{d}_m\right) + \mathbf{r}_T,
\end{equation}
where $\odot$ denotes element-wise multiplication. If $\mathcal{F}_m=\varnothing$, we set $\mathbf{d}_m=\mathbf{0}$. The discrepancy-based modulation then vanishes, and Eq.~\eqref{eq:enhanced_representation} reduces to $\mathbf{f}''_m=\mathbf{f}'_m+\mathbf{r}_T$, retaining the shared text residual. This fusion complements foreground text semantics with visual details to better distinguish visually similar vehicles.

\noindent\textbf{Prototype-Constrained Learning.}
We introduce Prototype-Constrained Learning (PCL) to promote intra-class compactness and inter-class separability in the enhanced representations. Each prototype is a weighted center of its identity's training features, with sample contributions determined by the silhouette coefficient~\cite{ROUSSEEUW198753}. This supervision encourages enhanced representations to be closer to their corresponding identity prototype than to those of other identities.

For each training sample $i$, we concatenate the enhanced features from the three modalities to form $\mathbf{f}''_i=[\mathbf{f}''_{i,R};\mathbf{f}''_{i,N};\mathbf{f}''_{i,T}]\in\mathbb{R}^{3D}$. Before prototype supervision begins at epoch $e_0$, we use the current model to extract each training sample's concatenated features before batch normalization. We then normalize these features to unit length and keep the resulting vectors $\mathbf{z}_i$ fixed for prototype construction. Let $\mathcal{Y}$ denote the training identity set and $\mathcal{I}_c$ the sample indices for identity $c\in\mathcal{Y}$. For sample $i$ with label $y_i$, we compute $a_i$ as its mean cosine distance to the remaining samples of the same identity, indexed by $n$:
\begin{equation}
\label{eq:intra_class_distance}
a_i = \frac{1}{|\mathcal{I}_{y_i}|-1} \sum_{n\in\mathcal{I}_{y_i}\setminus\{i\}} \left[ 1-\mathbf{z}_i^\top\mathbf{z}_n \right].
\end{equation}
Here, \(|\mathcal{I}_{y_i}|\) is the number of training samples belonging to identity \(y_i\). We further compute the average cosine distance from sample \(i\) to each other identity and take the minimum as the nearest inter-class distance \(b_i\):
\begin{equation}
\label{eq:inter_class_distance}
b_i = \min_{c\in\mathcal{Y}\setminus\{y_i\}} \frac{1}{|\mathcal{I}_c|} \sum_{n\in\mathcal{I}_c} \left[ 1-\mathbf{z}_i^\top\mathbf{z}_n \right].
\end{equation}
Here, \(|\mathcal{I}_c|\) denotes the number of training samples belonging to identity \(c\). Based on these two distances, we compute the silhouette coefficient~\cite{ROUSSEEUW198753} of sample \(i\) as follows.
\begin{equation}
\label{eq:silhouette}
s_i = \frac{b_i-a_i}{\max(a_i,b_i,\epsilon)}.
\end{equation}

Here, $\epsilon$ is a small positive constant introduced in the denominator for numerical stability. For samples belonging to identities with only one sample, or when no other identity is available, we set $s_i=0$. A larger positive silhouette coefficient suggests that a sample better represents its identity. For prototype construction, we define each sample's weight as $w_i=\max(s_i,0)$, retaining only the positive part of its silhouette coefficient. The normalized prototype $\mathbf{p}_c\in\mathbb{R}^{3D}$ for each eligible identity $c$ is given by:
\begin{equation}
\label{eq:identity_prototype}
\mathbf{p}_c =
\mathcal{N}\left(
\frac{\sum_{i\in\mathcal{I}_c} w_i\mathbf{z}_i}
{\sum_{i\in\mathcal{I}_c} w_i}
\right).
\end{equation}
A prototype is constructed only when the total weight $\sum_{i\in\mathcal{I}_c}w_i$ is positive and the L2 norm of the weighted center exceeds a small positive threshold $\epsilon_p$. Otherwise, no prototype is constructed for this identity, and its samples do not contribute to the prototype loss. Prototype supervision begins at epoch $e_0$, using prototypes constructed once immediately beforehand and kept fixed throughout subsequent training. Let $\mathcal{V}$ denote the indices of mini-batch samples whose identities have prototypes, and let $|\mathcal{V}|$ denote their number. With temperature fixed at $1$, we compute the prototype loss by averaging over these samples:
\begin{equation}
\label{eq:prototype_loss}
\mathcal{L}_{\mathrm{proto}}
=
-\frac{1}{|\mathcal{V}|}
\sum_{i\in\mathcal{V}}
\log
\frac{
\exp\left(\operatorname{sim}(\mathbf{f}''_i,\mathbf{p}_{y_i})\right)
}{
\sum_c
\exp\left(\operatorname{sim}(\mathbf{f}''_i,\mathbf{p}_c)\right)
}.
\end{equation}
Here, $c$ indexes the constructed identity prototypes. If $\mathcal{V}$ is empty, the prototype loss is set to zero. Identity and triplet losses continue to supervise the full mini-batch. This additional prototype supervision encourages the discrepancy-enhanced representations to retain identity-discriminative details, potentially reducing reliance on attributes shared across visually similar vehicles.

\subsection{Training Objective and Retrieval}
\label{sec:training}

As illustrated in Fig.~\ref{fig:framework}, DGVR is trained with an identity classification loss with label smoothing $\mathcal{L}_{\mathrm{ID}}$~\cite{Szegedy2016}, a batch-hard triplet loss $\mathcal{L}_{\mathrm{tri}}$~\cite{Hermans2017}, and a prototype loss $\mathcal{L}_{\mathrm{proto}}$. Prototype supervision is activated at epoch $e_0$, giving the following training objective:
\begin{equation}
\label{eq:training_objective}
\mathcal{L}(e)=
\begin{cases}
\mathcal{L}_{\mathrm{ID}}
+\lambda_{\mathrm{tri}}\mathcal{L}_{\mathrm{tri}},
& e<e_0,\\[2pt]
\mathcal{L}_{\mathrm{ID}}
+\lambda_{\mathrm{tri}}\mathcal{L}_{\mathrm{tri}}
+\lambda_{\mathrm{proto}}\mathcal{L}_{\mathrm{proto}},
& e\geq e_0,
\end{cases}
\end{equation}
where \(e\) denotes the current training epoch, and \(\lambda_{\mathrm{tri}}\) and \(\lambda_{\mathrm{proto}}\) weight the triplet and prototype losses, respectively. Table~\ref{tab:supp_config} in Section~\ref{sec:supp_implementation} of the supplementary material lists the loss weights and the epoch when prototype supervision begins for each dataset. During retrieval, we apply batch normalization followed by unit-length normalization to the concatenated three-modality representation \(\mathbf{f}''_i\). For each query, gallery samples are ranked in ascending order of Euclidean distance to the corresponding query representation.

%% file: sections/experiments.tex
\section{Experiments}
\label{sec:experiments}

\begin{table}[!t]
    \input{tables/comparison_rgbnt100_wmveid863}
\end{table}

\begin{table}[!t]
    {\input{tables/comparison_msvr310}\par}

    \centering
    \caption{Comparison of Our Method with IDEA and NEXT Using Their Respective Text Descriptions.}
    \label{tab:text_source_comparison}
    \footnotesize
    \setlength{\tabcolsep}{1.6pt}
    \renewcommand{\arraystretch}{1.16}
    \begin{tabular*}{\columnwidth}{@{\extracolsep{\fill}}llcccccc@{}}
        \toprule
        \multirow{2}{*}{\shortstack[l]{\textbf{Text}\\\textbf{source}}}
        & \multirow{2}{*}{\textbf{Dataset}}
        & \multicolumn{2}{c}{\textbf{Original}}
        & \multicolumn{2}{c}{\textbf{DGVR}}
        & \multicolumn{2}{c}{\textbf{Improvement}} \\
        \cmidrule(lr){3-4}\cmidrule(lr){5-6}\cmidrule(l){7-8}
        & & \textbf{mAP} & \textbf{R1} & \textbf{mAP} & \textbf{R1} & \textbf{mAP} & \textbf{R1} \\
        \midrule
        \multirow{2}{*}{\textbf{IDEA}~\cite{wang2025idea}}
        & RGBNT100  & 87.2 & 96.5 & \textbf{88.8} & \textbf{97.6} & +1.6 & +1.1 \\
        & MSVR310   & 47.0 & 62.4 & \textbf{59.9} & \textbf{75.1}  & +12.9 & +12.7 \\
        \midrule
        \multirow{2}{*}{\textbf{NEXT}~\cite{li2026next}}
        & MSVR310   & 60.8 & 79.0 & \textbf{67.0} & \textbf{79.7}  & +6.2 & +0.7 \\
        & WMVeID863 & 70.9 & 77.8 & \textbf{72.1} & \textbf{80.4}  & +1.2 & +2.6 \\
        \bottomrule
    \end{tabular*}
\end{table}

\subsection{Comparison with State-of-the-Art Methods}
\label{sec:sota}

We evaluate DGVR on RGBNT100~\cite{li2020multi}, WMVeID863~\cite{zheng2024facenet}, and MSVR310~\cite{ZHENG2023101901} using mAP and Rank-$K$ accuracy. Section~\ref{sec:supp_datasets} of the supplementary material describes the datasets and evaluation protocols, and Section~\ref{sec:supp_implementation} gives the implementation details. As shown in Tables~\ref{tab:main_rgbnt100_wmveid863} and~\ref{tab:main_msvr310}, DGVR achieves the highest mAP on all three benchmarks and the highest Rank-1 accuracy on WMVeID863 and MSVR310. On MSVR310, DGVR leads on all four metrics, surpassing DCG by 4.1 percentage points in mAP and NEXT by 0.7 percentage points in Rank-1 accuracy.

\par\noindent\textbf{Comparison using different text sources.}
Table~\ref{tab:text_source_comparison} shows the performance of DGVR, IDEA, and NEXT when DGVR uses descriptions from the corresponding method. DGVR achieves higher mAP and Rank-1 in all four comparisons. 

\subsection{Ablation Studies}
\label{sec:ablation}

We conduct ablation studies on RGBNT100 and WMVeID863 to evaluate FGFR, DGDL, and their components. The baseline uses the concatenated CLS features from the three modalities for retrieval, with both FGFR and DGDL disabled.

\noindent\textbf{Effects of Key Modules.}
Table~\ref{tab:module_ablation} presents the ablation results of different combinations of FGFR and DGDL on RGBNT100 and WMVeID863. The baseline in Row (a) achieves mAP/Rank-1 scores of 84.7\%/96.6\% on RGBNT100 and 69.7\%/77.0\% on WMVeID863. Adding FGFR in Row (b) improves mAP by 0.4 and 0.8 percentage points, respectively. DGDL alone in Row (c) increases mAP to 87.5\% and 70.9\%. Combining both modules in Row (d) achieves the best mAP/Rank-1 scores of 88.8\%/97.6\% and 72.1\%/80.4\%, demonstrating their complementary benefits. Params count trainable retrieval weights excluding the classifier. FLOPs include text encoding but exclude offline teacher localization, text generation, and cache construction. DGVR adds 1.1M parameters (1.3\%) and 17.9G FLOPs (26.2\%).

\input{tables/ablation_modules}

\noindent\textbf{Effects of Key Components in FGFR.}
Table~\ref{tab:fgfr_ablation} shows the effects of the two FGFR components with DGDL enabled. Using the foreground mask from SCL improves mAP by 0.6 and 0.5 percentage points on RGBNT100 and WMVeID863, respectively. Adding GFR yields a further 0.7 point mAP gain on both datasets.

\noindent\textbf{Effects of Key Components in DGDL.}
Table~\ref{tab:dgdl_ablation} shows the ablation results for the two DGDL components with FGFR enabled. DGE improves mAP by 1.4 and 0.6 percentage points on RGBNT100 and WMVeID863, respectively. PCL alone improves mAP by 0.8 and 1.1 points, respectively. Combining both components yields the highest mAP and Rank-1 on both datasets.
\input{tables/ablation_dgdl}

\input{tables/ablation_fgfr}

\subsection{Hyperparameter and Visualization Analysis}
\label{sec:hyperparameter}
\label{sec:visualization}

\noindent\textbf{Feature Distributions.}
Figure~\ref{fig:tsne_100} visualizes the fused features of the same 480 test samples from 12 identities on RGBNT100 using t-SNE. Compared with the baseline in (a), adding FGFR in (b) brings samples of the same identity closer together. Incorporating DGDL in (c) further tightens the identity clusters, particularly those highlighted by dashed circles. These qualitative observations support the complementary roles of FGFR and DGDL in learning identity-discriminative representations.

\noindent\textbf{Parameter Analysis.}
Figure~\ref{fig:loss_matrix} shows the joint sensitivity of
$\lambda_{\mathrm{tri}}$ and $\lambda_{\mathrm{proto}}$
on WMVeID863, with the identity loss weight fixed at 1.
Both mAP and Rank-1 are generally higher when
$\lambda_{\mathrm{tri}}$ lies in $[1,1.5]$, while smaller
values and values above 2 tend to reduce performance.
At $\lambda_{\mathrm{tri}}=1$, both metrics remain relatively
high for $\lambda_{\mathrm{proto}}$ in $[1.5,8]$.

\noindent\textbf{Effect of the FGFR Refinement Coefficient.}
Figure~\ref{fig:fgfr_lambda_sensitivity} shows the effect of the FGFR refinement coefficient $\gamma$ in Eq.~\eqref{eq:feature_refinement_delta} on RGBNT100 and WMVeID863, with other settings fixed. Our default $\gamma=0.05$ achieves the best Rank-1 on both datasets, the best mAP on RGBNT100, and near-best mAP on WMVeID863.

\noindent\textbf{Visualization of Foreground Localization in SCL.}
Figure~\ref{fig:fgfr_segmentation} shows four examples of foreground localization. The predicted masks retain the main vehicle regions while excluding much of the surrounding background. FGFR applies a shared mask to the RGB, NIR, and TIR images of each sample, providing spatially consistent foreground regions across modalities.

\begingroup
\setlength{\intextsep}{2pt}
\begin{figure}[t]
    \centering
    \includegraphics[width=\linewidth]{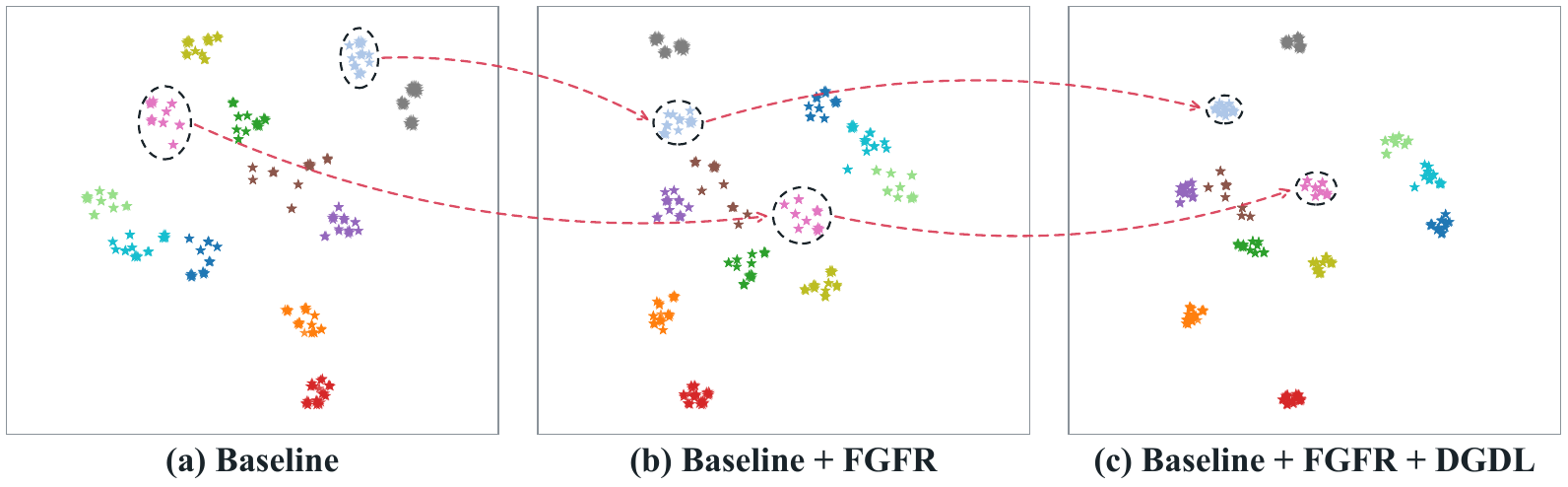}
    \caption{t-SNE~\cite{vandermaaten2008tsne} visualization of the fused feature distribution on RGBNT100: (a) Baseline, (b) Baseline + FGFR, and (c) Baseline + FGFR + DGDL (The full DGVR).}
    \label{fig:tsne_100}
\end{figure}

\begin{figure}[t]
    \centering
    \includegraphics[width=\linewidth]{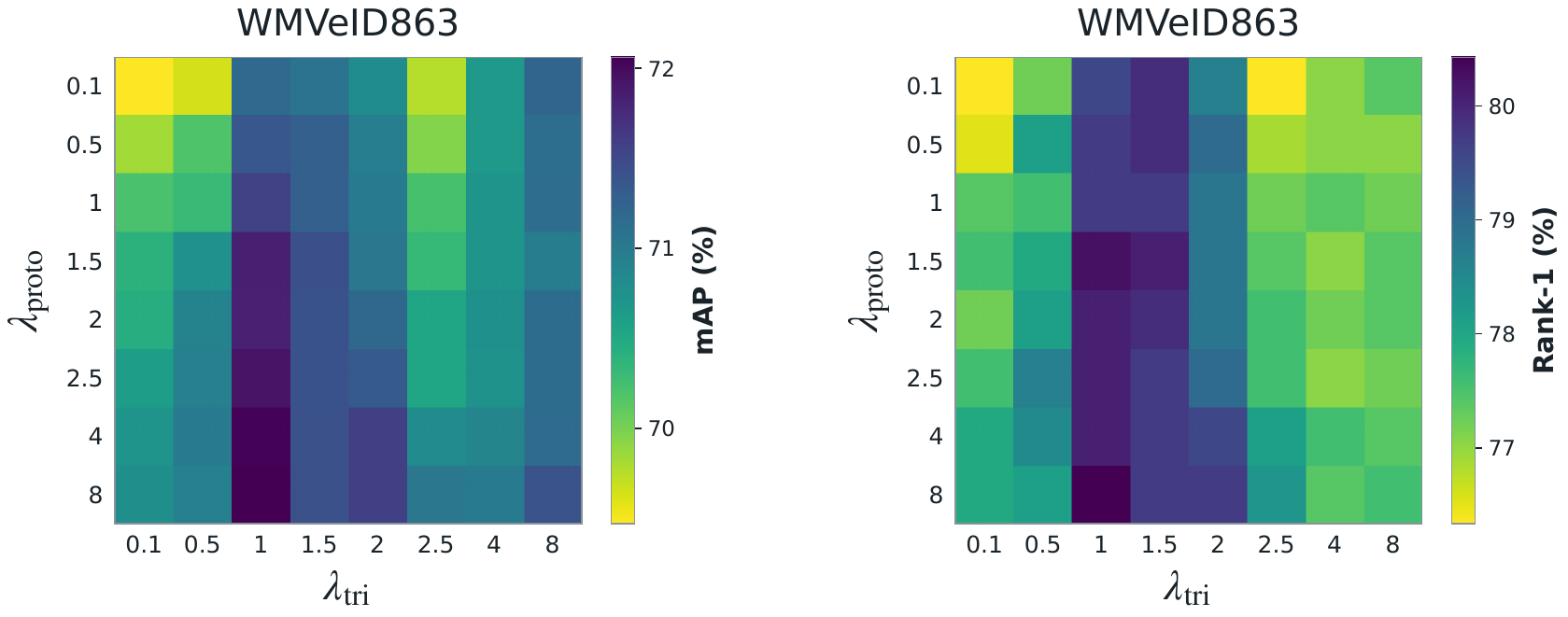}
    \caption{Sensitivity to $\lambda_{\mathrm{tri}}$ and $\lambda_{\mathrm{proto}}$ on WMVeID863.}
    \label{fig:loss_matrix}
\end{figure}

\begin{figure}[t]
    \centering
    \includegraphics[width=\linewidth]{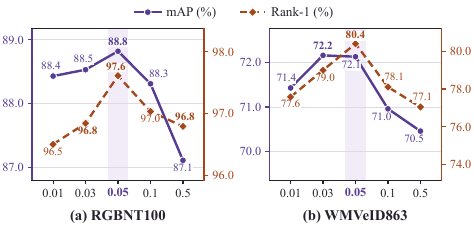}
    \caption{Effectiveness of the FGFR refinement coefficient on RGBNT100 and WMVeID863.}
    \label{fig:fgfr_lambda_sensitivity}

\end{figure}
\endgroup

\noindent\textbf{Visualization of Grad-CAM.}
Figure~\ref{fig:gradcam_fcdl} shows Grad-CAM responses of four variants on WMVeID863. DGVR highlights vehicle foreground and local details, such as grilles and headlights, across modalities, supporting the complementary roles of FGFR and DGDL.

\noindent\textbf{Visualization of visual–text attention discrepancy in DGDL.}
Figure~\ref{fig:attention_discrepancy} shows the substantial overlap among template-based descriptions of two visually similar vehicles. Visual attention concentrates on local regions, whereas text attention broadly covers shared appearance attributes, providing limited guidance on identity-specific details. Within the dashed ellipses, the discrepancy maps attenuate responses overlapping with text attention while retaining local visual cues insufficiently emphasized by the descriptions. These observations qualitatively support DGDL’s design of aggregating such cues to enhance the global representation beyond shared textual attributes.
\begingroup
\setlength{\intextsep}{1pt}
\begin{figure}[H]
    \centering
    \includegraphics[width=\linewidth]{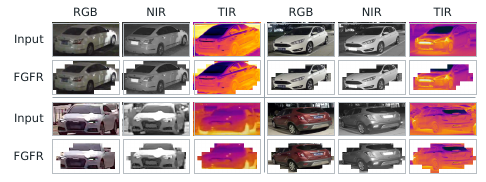}
    \caption{Visualization of foreground regions localized by FGFR. }
    \label{fig:fgfr_segmentation}
\end{figure}

\begin{figure}[H]
    \centering
    \includegraphics[width=\linewidth]{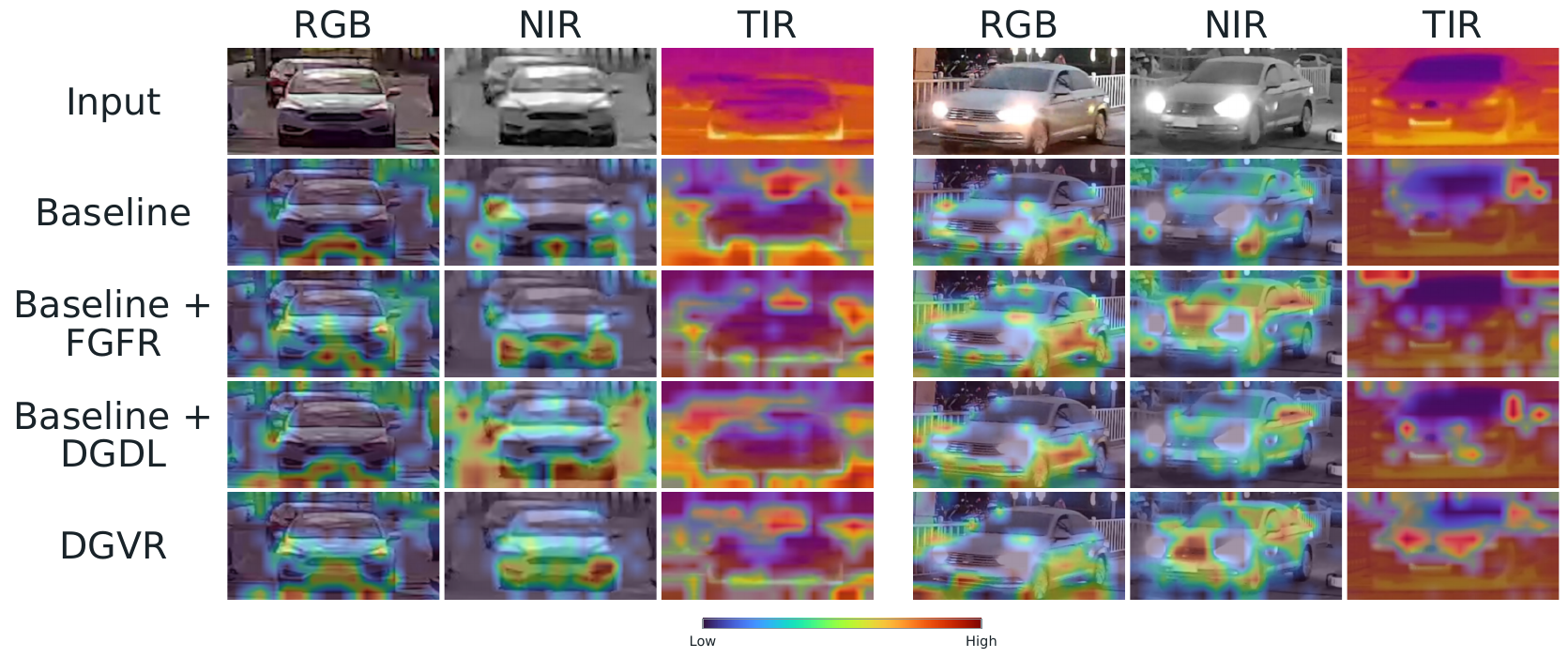}
    \caption{Visualization of activated feature regions on WMVeID863 using Grad-CAM.}
    \label{fig:gradcam_fcdl}
\end{figure}

\begin{figure}[H]
    \centering
    \makebox[\linewidth][l]{\hspace*{0.05\linewidth}\includegraphics[width=\linewidth]{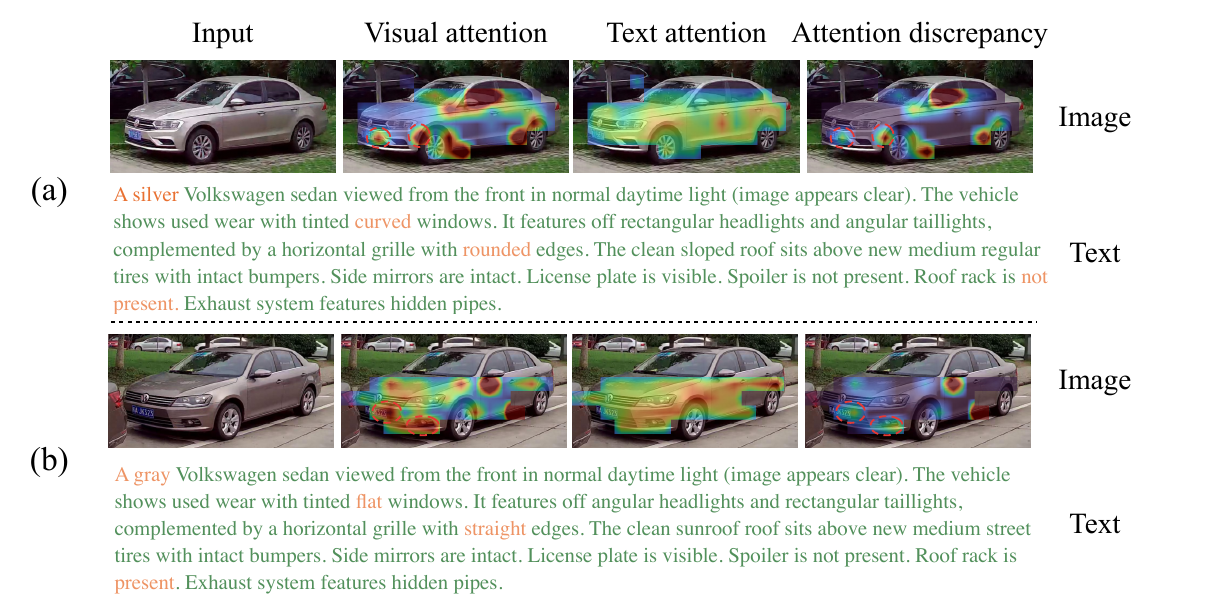}}
    \caption{Visualization of visual–text attention discrepancy in DGDL.}
    \label{fig:attention_discrepancy}
\end{figure}
\endgroup

%% file: tables/comparison_rgbnt100_wmveid863.tex
\centering
\caption{Comparison on RGBNT100 and WMVeID863 (\%). The best and second-best results are shown in \textbf{bold} and \underline{underlined}, respectively. A dash denotes unavailable results. $\dagger$ denotes CLIP-based methods, $*$ denotes ViT-based methods, and unmarked methods are CNN-based.}
\label{tab:main_rgbnt100_wmveid863}
\footnotesize
\setlength{\tabcolsep}{4pt}
\renewcommand{\arraystretch}{1.08}
\resizebox{\linewidth}{!}{\begin{tabular}{clcrrrr}
\toprule
 & \multirow{2}{*}{\textbf{Methods}} & \multirow{2}{*}{\textbf{Venue}} & \multicolumn{2}{c}{\textbf{RGBNT100}} & \multicolumn{2}{c}{\textbf{WMVeID863}} \\
\cmidrule(lr){4-5}\cmidrule(lr){6-7}
 & & & mAP & R-1 & mAP & R-1 \\
\midrule
\multirow{4}{*}{\rotatebox[origin=c]{90}{Single}} & BoT~\cite{luo2019bag} & CVPRW'19 & 78.0 & 95.1 & 51.1 & 55.7 \\
 & OSNet~\cite{zhou2019omni} & ICCV'19 & 75.0 & 95.6 & 42.9 & 46.8 \\
 & AGW~\cite{ye2021deep} & TPAMI'22 & 73.1 & 92.7 & 30.3 & 35.3 \\
 & TransReID$^{*}$~\cite{he2021transreid} & ICCV'21 & 75.6 & 92.9 & 67.0 & 74.7 \\
\midrule
\multirow{13}{*}{\rotatebox[origin=c]{90}{Multi-modal}} & HAMNet~\cite{li2020multi} & AAAI'20 & 74.5 & 93.3 & 45.6 & 48.5 \\
 & PFNet~\cite{zheng2021robust} & AAAI'21 & 68.1 & 94.1 & 50.1 & 55.9 \\
 & IEEE~\cite{wang2022interact} & AAAI'22 & 61.3 & 87.8 & 45.9 & 48.6 \\
 & TOP-ReID$^{*}$~\cite{wang2024top} & AAAI'24 & 81.2 & 96.4 & 67.7 & 75.3 \\
 & DeMo$^{\dagger}$~\cite{wang2025DeMo} & AAAI'25 & 86.2 & 97.6 & 68.8 & 77.2 \\
 & IDEA$^{\dagger}$~\cite{wang2025idea} & CVPR'25 & 87.2 & 96.5 & -- & -- \\
 & ICPL-ReID$^{\dagger}$~\cite{li2026icpl} & TMM'26 & 87.0 & \textbf{98.6} & 67.2 & 74.0 \\
 & Signal$^{\dagger}$~\cite{liu2026signal} & AAAI'26 & 86.3 & 97.6 & 67.8 & 76.2 \\
 & PEFT-BoA$^{\dagger}$~\cite{li2026peft} & AAAI'26 & 85.1 & 97.8 & 68.8 & 75.4 \\
 & CCL$^{\dagger}$~\cite{su2026correspondence} & ICML'26 & 88.0 & \underline{98.0} & -- & -- \\
 & PRISM$^{\dagger}$~\cite{11623400} & TIP'26 & 86.1 & 97.8 & 70.7 & 78.1 \\
 & NEXT$^{\dagger}$~\cite{li2026next} & TIFS'26 & \underline{88.2} & 97.7 & 70.9 & 77.8 \\
 & DCG$^{\dagger}$~\cite{DCG} & TCSVT'26 & 87.6 & 97.6 & \underline{71.4} & \underline{80.1} \\
\midrule
\rowcolor{black!7}
 & \textbf{DGVR}$^{\dagger}$ & \textbf{Ours} & \textbf{88.8} & 97.6 & \textbf{72.1} & \textbf{80.4} \\
\bottomrule
\end{tabular}}

%% file: tables/comparison_msvr310.tex
\centering
\caption{Performance comparison with single-modal and multi-modal vehicle re-identification methods on MSVR310}
\label{tab:main_msvr310}
\footnotesize
\setlength{\tabcolsep}{4pt}
\renewcommand{\arraystretch}{1.08}
\resizebox{\linewidth}{!}{\begin{tabular}{clcrrrr}
\toprule
 & \multirow{2}{*}{\textbf{Methods}} & \multirow{2}{*}{\textbf{Venue}} & \multicolumn{4}{c}{\textbf{MSVR310}} \\
\cmidrule(lr){4-7}
 & & & mAP & R-1 & R-5 & R-10 \\
\midrule
\multirow{4}{*}{\rotatebox[origin=c]{90}{Single}} & BoT~\cite{luo2019bag} & CVPRW'19 & 23.5 & 38.4 & 56.8 & 64.8 \\
 & OSNet~\cite{zhou2019omni} & ICCV'19 & 28.7 & 44.8 & 66.2 & 73.1 \\
 & AGW~\cite{ye2021deep} & TPAMI'22 & 28.9 & 46.9 & 64.3 & 70.7 \\
 & TransReID$^{*}$~\cite{he2021transreid} & ICCV'21 & 26.9 & 43.5 & 62.4 & 70.7 \\
\midrule
\multirow{13}{*}{\rotatebox[origin=c]{90}{Multi-modal}} & HAMNet~\cite{li2020multi} & AAAI'20 & 27.1 & 42.3 & 61.6 & 69.5 \\
 & PFNet~\cite{zheng2021robust} & AAAI'21 & 23.5 & 37.4 & 57.0 & 67.3 \\
 & IEEE~\cite{wang2022interact} & AAAI'22 & 21.0 & 41.0 & 57.7 & 65.0 \\
 & TOP-ReID$^{*}$~\cite{wang2024top} & AAAI'24 & 35.9 & 44.6 & -- & -- \\
 & DeMo$^{\dagger}$~\cite{wang2025DeMo} & AAAI'25 & 49.2 & 59.8 & -- & -- \\
 & IDEA$^{\dagger}$~\cite{wang2025idea} & CVPR'25 & 47.0 & 62.4 & -- & -- \\
 & ICPL-ReID$^{\dagger}$~\cite{li2026icpl} & TMM'26 & 56.9 & 77.7 & 87.6 & 91.5 \\
 & Signal$^{\dagger}$~\cite{liu2026signal} & AAAI'26 & 53.6 & 71.9 & -- & -- \\
 & PEFT-BoA$^{\dagger}$~\cite{li2026peft} & AAAI'26 & 57.4 & 74.5 & -- & -- \\
 & CCL$^{\dagger}$~\cite{su2026correspondence} & ICML'26 & 53.8 & 69.5 & -- & -- \\
 & PRISM$^{\dagger}$~\cite{11623400} & TIP'26 & 47.6 & 64.8 & -- & -- \\
 & NEXT$^{\dagger}$~\cite{li2026next} & TIFS'26 & 60.8 & \underline{79.0} & 89.2 & 92.2 \\
 & DCG$^{\dagger}$~\cite{DCG} & TCSVT'26 & \underline{62.9} & 77.5 & \underline{91.7} & \underline{94.2} \\
\midrule
\rowcolor{black!7}
 & \textbf{DGVR}$^{\dagger}$ & \textbf{Ours} & \textbf{67.0} & \textbf{79.7} & \textbf{92.4} & \textbf{94.6} \\
\bottomrule
\end{tabular}}

%% file: tables/ablation_modules.tex
\begin{table}[t]
    \centering
    \caption{Ablation studies of different modules.}
    \label{tab:module_ablation}
    \footnotesize
    \setlength{\tabcolsep}{1.42pt}
    \renewcommand{\arraystretch}{1.04}
    \begin{tabularx}{\columnwidth}{ccc*{4}{>{\centering\arraybackslash}X}cc}
        \toprule
        \multirow{2}{*}{\textbf{Index}} &
        \multicolumn{2}{c}{\textbf{Modules}} &
        \multicolumn{2}{c}{\textbf{RGBNT100}} &
        \multicolumn{2}{c}{\textbf{WMVeID863}} &
        \textbf{Params} & \textbf{FLOPs} \\
        \cmidrule(lr){2-3}\cmidrule(lr){4-5}\cmidrule(lr){6-7}\cmidrule(lr){8-8}\cmidrule(l){9-9}
        & FGFR & DGDL & mAP & R-1 & mAP & R-1 & M & G \\
        \midrule
        (a) & $\times$ & $\times$ & 84.7 & 96.6 & 69.7 & 77.0 & 86.1 & 68.3 \\
        (b) & $\checkmark$ & $\times$ & 85.1 & 96.1 & 70.5 & 77.8 & 86.7 & 68.3 \\
        (c) & $\times$ & $\checkmark$ & 87.5 & 96.2 & 70.9 & 77.9 & 86.7 & 86.2 \\
        \rowcolor{black!8}
        (d) & $\checkmark$ & $\checkmark$ & \textbf{88.8} & \textbf{97.6} & \textbf{72.1} & \textbf{80.4} & 87.2 & 86.2 \\
        \bottomrule
    \end{tabularx}
\end{table}

%% file: tables/ablation_dgdl.tex
\begin{table}[t]
    \centering
    \caption{Comparison with different components in DGDL.}
    \label{tab:dgdl_ablation}
    \footnotesize
    \setlength{\tabcolsep}{2.25pt}
    \renewcommand{\arraystretch}{1.04}
    \begin{tabularx}{\columnwidth}{ccc*{4}{>{\centering\arraybackslash}X}}
        \toprule
        \multirow{2}{*}{\textbf{Index}} &
        \multicolumn{2}{c}{\textbf{DGDL}} &
        \multicolumn{2}{c}{\textbf{RGBNT100}} &
        \multicolumn{2}{c}{\textbf{WMVeID863}} \\
        \cmidrule(lr){2-3}\cmidrule(lr){4-5}\cmidrule(l){6-7}
        & \shortstack{DGE} & \shortstack{PCL} & mAP & R-1 & mAP & R-1 \\
        \midrule
        (a) & $\times$ & $\times$ & 85.1 & 96.1 & 70.5 & 77.8 \\
        (b) & $\checkmark$ & $\times$ & 86.5 & 96.6 & 71.1 & 79.4 \\
        (c) & $\times$ & $\checkmark$ & 85.9 & 95.6 & 71.6 & 78.1 \\
        \rowcolor{black!8}
        (d) & $\checkmark$ & $\checkmark$ & \textbf{88.8} & \textbf{97.6} & \textbf{72.1} & \textbf{80.4} \\
        \bottomrule
    \end{tabularx}
\end{table}

%% file: tables/ablation_fgfr.tex
\begin{table}[t]
    \centering
    \caption{Comparison with different components in FGFR.}
    \label{tab:fgfr_ablation}
    \footnotesize
    \setlength{\tabcolsep}{2.25pt}
    \renewcommand{\arraystretch}{1.04}
    \begin{tabularx}{\columnwidth}{ccc*{4}{>{\centering\arraybackslash}X}}
        \toprule
        \multirow{2}{*}{\textbf{Index}} &
        \multicolumn{2}{c}{\textbf{FGFR}} &
        \multicolumn{2}{c}{\textbf{RGBNT100}} &
        \multicolumn{2}{c}{\textbf{WMVeID863}} \\
        \cmidrule(lr){2-3}\cmidrule(lr){4-5}\cmidrule(l){6-7}
        & \shortstack{SCL} & \shortstack{GFR} & mAP & R-1 & mAP & R-1 \\
        \midrule
        (a) & $\times$ & $\times$ & 87.5 & 96.2 & 70.9 & 77.9 \\
        (b) & $\checkmark$ & $\times$ & 88.1 & 96.7 & 71.4 & 79.0 \\
        \rowcolor{black!8}
        (c) & $\checkmark$ & $\checkmark$ & \textbf{88.8} & \textbf{97.6} & \textbf{72.1} & \textbf{80.4} \\
        \bottomrule
    \end{tabularx}
\end{table}

%% file: sections/conclusion.tex
\section{Conclusion}
\label{sec:conclusion}
We presented DGVR, a multi-modal vehicle re-identification framework incorporating textual semantics while mitigating bias from overlapping descriptions. FGFR localizes vehicle regions and refines global representations by suppressing background interference and emphasizing foreground features. DGDL combines visual–text attention discrepancies with identity prototype supervision to emphasize details template-based descriptions overlook. Experiments on RGBNT100, WMVeID863, and MSVR310 demonstrate competitive performance and validate both modules, showing how identity-discriminative details complement shared textual semantics.

%% file: supplementary/X_suppl.tex
\clearpage
\appendix
\setcounter{figure}{0}
\setcounter{table}{0}
\setcounter{equation}{0}
\renewcommand{\thefigure}{S\arabic{figure}}
\renewcommand{\thetable}{S\arabic{table}}
\renewcommand{\theequation}{S\arabic{equation}}
\renewcommand{\theHfigure}{supp.\arabic{figure}}
\renewcommand{\theHtable}{supp.\arabic{table}}
\renewcommand{\theHequation}{supp.\arabic{equation}}
\maketitlesupplementary\raggedbottom

\section{Overview}
\label{sec:supp_overview}
This supplementary material describes the implementation of Discrepancy-Guided Visual Refinement (DGVR). Sections~\ref{sec:supp_datasets} and~\ref{sec:supp_implementation} cover the datasets, retrieval protocols, and training settings. Section~\ref{sec:supp_criterion} explains how Foreground-Guided Feature Refinement (FGFR) selects a foreground threshold for each sample. Section~\ref{sec:supp_sharing} measures how much vehicle descriptions overlap within and across identities. Section~\ref{sec:supp_ablations} examines text fusion, detail modulation, and foreground patch weighting in Discrepancy-Guided Detail Learning (DGDL). Section~\ref{sec:supp_qualitative} illustrates foreground localization, retrieval results, and failure cases.

\section{Datasets and Evaluation Protocols}
\label{sec:supp_datasets}
\noindent\textbf{Dataset Statistics and Splits.}
We evaluate DGVR on RGBNT100~\cite{li2020multi}, WMVeID863~\cite{zheng2024facenet}, and MSVR310~\cite{ZHENG2023101901}. Each sample comprises three images of the same vehicle, one each in the visible (RGB), near-infrared (NIR), and thermal infrared (TIR) modalities. Table~\ref{tab:supp_datasets} gives the published benchmark sizes. We use fixed training and test lists.

\begin{table}[htbp]
\centering
\caption{Vehicle identities and image triplets in each dataset.}
\label{tab:supp_datasets}
\small
\setlength{\tabcolsep}{4pt}
\renewcommand{\arraystretch}{1.1}
\begin{tabular}{lrr}
\toprule
Dataset & Vehicle identities & Image triplets \\
\midrule
RGBNT100 & 100 & 17,250 \\
WMVeID863 & 863 & 4,709 \\
MSVR310 & 310 & 2,087 \\
\bottomrule
\end{tabular}
\end{table}

\noindent\textbf{Evaluation Metrics and Protocols.}
We report mean average precision (mAP), the mean of the average precision (AP) scores over queries with at least one valid gallery match~\cite{7410490}. We also report Rank-1 accuracy from the cumulative matching characteristic (CMC) curve~\cite{ye2021deep} on all three datasets, and Rank-5 and Rank-10 on MSVR310. Gallery samples with the same identity as the query are excluded if they also come from the same camera on RGBNT100 and WMVeID863, or from the same scene on MSVR310. We evaluate with all three modalities and without re-ranking.

\section{Additional Implementation Details}
\label{sec:supp_implementation}

\noindent\textbf{Training Configuration.}
We implement DGVR in PyTorch~\cite{NEURIPS2019_bdbca288} with a Vision Transformer (ViT-B/16)~\cite{dosovitskiy2021an} initialized from Contrastive Language--Image Pretraining (CLIP) weights~\cite{radford2021learning}. We train for 50 epochs using Adam~\cite{kingma2015adam}, a batch size of 64, and random seed 1111. Images are resized to $128\times256$. Training augmentations include random horizontal flipping, random erasing~\cite{Zhong_Zheng_Kang_Li_Yang_2020}, and modality dropout~\cite{neverova2015moddrop}. For each modality, we normalize inputs with a mean and standard deviation of 0.5. We clip the gradient norm to 5 and use a weight decay of $10^{-4}$ for all parameter groups except DGDL, for which it is zero.

\begin{table}[htbp]
\centering
\caption{Dataset-specific training settings of DGVR. $K$ is the number of image triplets per identity and $P$ is the number of identities per batch.}
\label{tab:supp_config}
\footnotesize
\setlength{\tabcolsep}{2pt}
\renewcommand{\arraystretch}{1.08}
\begin{tabular*}{\linewidth}{@{\extracolsep{\fill}}lccc@{}}
\toprule
Setting & RGBNT100 & WMVeID863 & MSVR310 \\
\midrule
Batch composition $(P,K)$ & $(4,16)$ & $(16,4)$ & $(32,2)$ \\
Warm-up epochs & 5 & 15 & 0 \\
Prototype supervision start & 10 & 25 & 10 \\
Modality dropout start & 10 & 30 & 10 \\
Backbone learning rate & $5\times10^{-6}$ & $5\times10^{-6}$ & $5\times10^{-6}$ \\
FGFR learning rate & $3\times10^{-4}$ & $3\times10^{-4}$ & $3\times10^{-4}$ \\
DGDL learning rate & $5\times10^{-4}$ & $7.5\times10^{-5}$ & $5\times10^{-4}$ \\
Classifier weight learning rate & $3.5\times10^{-4}$ & $3.5\times10^{-4}$ & $5\times10^{-4}$ \\
$(\lambda_{\mathrm{ID}},\lambda_{\mathrm{tri}},\lambda_{\mathrm{proto}})$ & $(1,2.5,0.5)$ & $(1,1,8)$ & $(1,1.5,1)$ \\
Camera embedding & No & Yes & No \\
Learning-rate noise & Yes & Yes & No \\
\bottomrule
\end{tabular*}
\end{table}

Table~\ref{tab:supp_config} summarizes the dataset-specific training settings. We apply cosine learning-rate scheduling~\cite{DBLP:conf/iclr/LoshchilovH17} over 50 epochs. The scheduler base rate is $3.5\times10^{-4}$ on RGBNT100 and WMVeID863 and $5\times10^{-6}$ on MSVR310. The warm-up starting rate and minimum rate are 0.1 and 0.001 times the scheduler base rate.

\noindent\textbf{Foreground Descriptions.}
For RGBNT100, we use foreground descriptions from IDEA~\cite{wang2025idea}. For WMVeID863 and MSVR310, we use descriptions from NEXT~\cite{li2026next}.

\noindent\textbf{Background Descriptions.}
We use the vision--language model (VLM) qwen3.8-flash to generate a background description for each RGB, NIR, or TIR image. We run the model offline at temperature~0 using the prompt below, where \textquoteleft{}\textit{\{modality\}}\textquoteright{} denotes the input modality.

\par\smallskip
\begin{figure}[!t]\noindent\begingroup\setlength{\fboxsep}{6pt}\fbox{%
\begin{minipage}{\dimexpr\linewidth-2\fboxsep-2\fboxrule\relax}
\small\raggedright
{\normalsize\bfseries VLM prompt}\par\smallskip
Identify the background elements that are visible or reasonably supported by visual evidence in the current image.
\par
Image modality: \textit{\{modality\}}
\par
For partially visible, blurred, or occluded elements, mark them as \textit{present} if there is visual evidence supporting their presence; otherwise, mark them as \textit{absent}. Do not infer the presence of elements solely from scene assumptions.
\par
Exclude the main target vehicle and its parts. Shadows cast onto the ground may be included.
\par
Return only a JSON object containing the following 20 keys, preserving their names and order. Use only \textit{present} or \textit{absent} for each value. Do not add explanations, Markdown, or a background sentence. The values below are placeholders; evaluate every attribute independently based on the image.
\par
{\rmfamily\footnotesize\raggedright\{ \mbox{"\textit{bare\_soil}": "\textit{absent}",} \mbox{"\textit{rock}": "\textit{absent}",} \mbox{"\textit{streetlight}": "\textit{absent}",} \mbox{"\textit{road}": "\textit{absent}",} \mbox{"\textit{building}": "\textit{absent}",} \mbox{"\textit{wall}": "\textit{absent}",} \mbox{"\textit{fence}": "\textit{absent}",} \mbox{"\textit{guardrail}": "\textit{absent}",} \mbox{"\textit{traffic\_sign}": "\textit{absent}",} \mbox{"\textit{traffic\_light}": "\textit{absent}",} \mbox{"\textit{tree}": "\textit{absent}",} \mbox{"\textit{shrub}": "\textit{absent}",} \mbox{"\textit{grass}": "\textit{absent}",} \mbox{"\textit{water}": "\textit{absent}",} \mbox{"\textit{sky}": "\textit{absent}",} \mbox{"\textit{snow}": "\textit{absent}",} \mbox{"\textit{person}": "\textit{absent}",} \mbox{"\textit{animal}": "\textit{absent}",} \mbox{"\textit{shadow}": "\textit{absent}",} \mbox{"\textit{sidewalk}": "\textit{absent}"} \}\par}
\end{minipage}}\endgroup\end{figure}

We combine the VLM's attribute predictions with the template \textquoteleft{}\textit{The background contains: \textless{}elements\textgreater{}.}\textquoteright{} to obtain the background description $b_m$ for modality $m$.

\noindent\textbf{Implementation of Key Components.}
Semantic Contrastive Localization (SCL) extracts patch features from a frozen CLIP teacher using SCLIP's correlative self-attention~\cite{wang2024sclip}. The visual encoder uses a stride of 16 pixels, and Otsu thresholding uses 64 histogram bins. If no background element is detected, the background description is empty and its feature is zero. Otherwise, we encode the background description with CLIP. Global Feature Refinement (GFR) uses a query temperature of $\tau_A=0.1$ and a refinement coefficient of $\gamma=0.05$. The attention temperature in Discrepancy-Guided Enhancement (DGE) is $\tau_B=0.07$. Prototype-Constrained Learning (PCL) uses a temperature of 1.

For an empty region, GFR sets both the pooled feature and the corresponding refinement direction to zero. If the foreground is empty, DGE sets the detail vector $\mathbf{d}_m$ to zero and retains the shared text residual.

\begingroup
\setlength{\abovedisplayskip}{6pt}
\setlength{\belowdisplayskip}{6pt}
\section{Otsu-Based Foreground Localization}
\label{sec:supp_criterion}

\noindent\textbf{Grouping Patches by Score.}
At each patch location $r$, Semantic Contrastive Localization (SCL) compares the patch with the foreground and background descriptions. The score $\delta_r$ is the foreground cosine similarity minus the background cosine similarity, averaged across RGB, NIR, and TIR. A larger score indicates a stronger preference for the foreground. We apply the sigmoid function to obtain $\hat{\delta}_r=\sigma(\delta_r)$. For each candidate threshold $\theta\in\mathcal{H}\subset(0,1)$, we split the $N_p$ patches into a low-score group $\mathcal{C}_0(\theta)$ and a high-score group $\mathcal{C}_1(\theta)$.
\begin{gather}
\mathcal{C}_0(\theta)=\{r : \hat{\delta}_r<\theta\}, \label{eq:supp_low_group}\\
\mathcal{C}_1(\theta)=\{r : \hat{\delta}_r\geq\theta\}. \label{eq:supp_high_group}
\end{gather}
For group $c$, $\omega_c(\theta)=|\mathcal{C}_c(\theta)|/N_p$ is its share of all patches and $\mu_c(\theta)$ is its mean score. The derivation below considers splits in which both groups contain patches.

\noindent\textbf{Choosing the Threshold.}
Otsu's method~\cite{4310076} selects the split that minimizes the weighted average of the two group variances. The mean score over all patches is
\begin{equation}
\mu=\frac{1}{N_p}\sum_{r=1}^{N_p}\hat{\delta}_r.
\end{equation}
Within group $c$, the variance measures how far patch scores fall from their group mean,
\begin{equation}
v_c(\theta)=\frac{1}{|\mathcal{C}_c(\theta)|}
\sum_{r\in\mathcal{C}_c(\theta)}(\hat{\delta}_r-\mu_c(\theta))^2.
\end{equation}
Let $V=\frac{1}{N_p}\sum_{r=1}^{N_p}(\hat{\delta}_r-\mu)^2$ denote the variance over all patches. For a patch in group $c$, its difference from $\mu$ is the sum of $\hat{\delta}_r-\mu_c(\theta)$ and $\mu_c(\theta)-\mu$. When we square and average, the cross term vanishes because the differences from each group mean sum to zero. This gives the decomposition
\begin{equation}
V=V_{\mathrm{within}}(\theta)+V_{\mathrm{between}}(\theta).
\end{equation}
The within-group term averages the two group variances, weighting each by its share of the patches,
\begin{equation}
V_{\mathrm{within}}(\theta)=\sum_{c=0}^1\omega_c(\theta)v_c(\theta).
\label{eq:supp_within_component}
\end{equation}
The between-group term measures how far the two group means lie from the overall mean,
\begin{equation}
V_{\mathrm{between}}(\theta)=\sum_{c=0}^1\omega_c(\theta)[\mu_c(\theta)-\mu]^2.
\label{eq:supp_between_component}
\end{equation}
For two groups, the between-group term simplifies to
\begin{equation}
V_{\mathrm{between}}(\theta)=\omega_0(\theta)\omega_1(\theta)
\left[\mu_0(\theta)-\mu_1(\theta)\right]^2.
\label{eq:supp_between}
\end{equation}
Changing the threshold leaves the total variance fixed. The split with the smallest within-group variance therefore has the largest between-group variance. This gives the threshold used in SCL,
\begin{equation}
\theta_{\mathrm{Otsu}}=\arg\max_{\theta\in\mathcal{H}}
\omega_0(\theta)\omega_1(\theta)\left[\mu_0(\theta)-\mu_1(\theta)\right]^2.
\label{eq:supp_otsu}
\end{equation}
To estimate the threshold, SCL groups the patch scores into 64 equal-width bins on $[0,1]$. It estimates the group means from the bin centers and returns the center of the bin with the highest between-group variance.

\noindent\textbf{Foreground Patch Selection.}
A patch enters the initial foreground mask if its score reaches the Otsu threshold and its average foreground similarity is at least as high as its average background similarity. The second condition is $\delta_r\geq0$. Since the sigmoid is increasing and maps zero to $0.5$, the two conditions can be written together as
\begin{equation}
\begin{aligned}M_r&=\mathbf{1}\!\left[\delta_r\geq0\right]
     \mathbf{1}\!\left[\hat{\delta}_r\geq\theta_{\mathrm{Otsu}}\right]
  \\ &=\mathbf{1}\!\left[\hat{\delta}_r\geq\max(\theta_{\mathrm{Otsu}},0.5)\right].
\end{aligned}
\label{eq:supp_floor}
\end{equation}
\endgroup

\section{Analysis of Description Overlap}
\label{sec:supp_sharing}

We measure overlap between vehicle descriptions using Recall-Oriented Understudy for Gisting Evaluation (ROUGE)~\cite{lin-2004-rouge}. ROUGE-1 measures overlap in individual words, and ROUGE-2 measures overlap in adjacent word pairs. ROUGE-L uses the length of the longest common subsequence (LCS) of words, which may be separated by other words in either description.

Matching is case-insensitive. Each sequence of letters or digits counts as one word. For two descriptions $A$ and $B$, let $g$ be a sequence of $n$ consecutive words. We use $n=1$ for ROUGE-1 and $n=2$ for ROUGE-2. Let $C_A(g)$ and $C_B(g)$ count its occurrences in each description, and let $N_n(A)$ and $N_n(B)$ count all such sequences in each. We write $|A|$ and $|B|$ for their respective word counts and compute the symmetric F1 scores
\begin{gather}
F_n(A,B)=\frac{2\sum_g\min(C_A(g),C_B(g))}{N_n(A)+N_n(B)},\\[3pt]
F_L(A,B)=\frac{2\,\mathrm{LCS}(A,B)}{|A|+|B|}.
\end{gather}

We analyze foreground descriptions from NEXT~\cite{li2026next} on the MSVR310 test split. Within each modality, we count each unordered pair of descriptions once. In each modality, the 1,055 descriptions yield 555,985 pairs, including 5,182 from the same vehicle and 550,803 from different vehicles. Table~\ref{tab:supp_rouge} reports the mean F1 score for each group.

\begin{table}[t]
\centering
\caption{Description overlap on the MSVR310 test split. Pair counts refer to unordered description pairs within one modality. The three rightmost columns give mean ROUGE F1 scores (\%).}
\label{tab:supp_rouge}
\footnotesize\setlength{\tabcolsep}{2pt}
\begin{tabular*}{\linewidth}{@{\extracolsep{\fill}}llrrrr@{}}
\toprule
Modality & Vehicle ID & Pairs & ROUGE-1 & ROUGE-2 & ROUGE-L \\
\midrule
RGB & Same & 5,182 & 89.3 & 79.5 & 89.0 \\
 & Different & 550,803 & 85.1 & 73.0 & 84.7 \\
\addlinespace[2pt]
NIR & Same & 5,182 & 89.4 & 79.4 & 89.0 \\
 & Different & 550,803 & 86.6 & 74.9 & 86.3 \\
\addlinespace[2pt]
TIR & Same & 5,182 & 89.3 & 79.4 & 89.0 \\
 & Different & 550,803 & 87.5 & 76.4 & 87.2 \\
\bottomrule
\end{tabular*}
\end{table}

\section{Additional Ablation Studies}
\label{sec:supp_ablations}
\begingroup
\setlength{\intextsep}{5pt plus 1pt minus 1pt}
\captionsetup[table]{position=top,skip=3pt}
\setlength{\tabcolsep}{2pt}

\noindent\textbf{Effects of Key Components in DGE.}
Table~\ref{tab:supp_dge_branches} shows how residual text fusion and detail modulation affect retrieval performance. FGFR and PCL are enabled in all configurations. With the text residual alone, mAP is 88.2\% on RGBNT100 and 70.7\% on WMVeID863. Adding detail modulation raises scores to 88.8\% and 72.1\%, respectively.

\begin{table}[H]
\centering
\caption{Comparison with different components in DGE.}
\label{tab:supp_dge_branches}
\footnotesize
\setlength{\tabcolsep}{2pt}
\begin{tabularx}{\linewidth}{ccc*{4}{>{\centering\arraybackslash}X}}
\toprule
\multirow{2}{*}{\textbf{Index}} & \multicolumn{2}{c}{\textbf{DGE}} & \multicolumn{2}{c}{\textbf{RGBNT100}} & \multicolumn{2}{c}{\textbf{WMVeID863}} \\
\cmidrule(lr){2-3}\cmidrule(lr){4-5}\cmidrule(l){6-7}
 & \shortstack{Text residual\\fusion} & \shortstack{Detail\\modulation} & mAP & Rank-1 & mAP & Rank-1 \\
\midrule
(a) & $\times$ & $\times$ & 85.9 & 95.6 & 71.6 & 78.1 \\
(b) & $\checkmark$ & $\times$ & 88.2 & 96.6 & 70.7 & 78.1 \\
\rowcolor{black!8}
(c) & $\checkmark$ & $\checkmark$ & \textbf{88.8} & \textbf{97.6} & \textbf{72.1} & \textbf{80.4} \\
\bottomrule
\end{tabularx}
\end{table}

Table~\ref{tab:supp_dge_weights} compares four weighting strategies for foreground patches on WMVeID863. Uniform weighting gives each patch equal weight, while visual attention uses the weight assigned by the global visual feature. The other two strategies subtract sentence attention from visual attention for each patch. One averages these differences across sentences before setting negative values to zero. DGVR sets negative differences to zero for each sentence before averaging, so they cannot cancel positive differences. DGVR achieves 72.1\% mAP and 80.4\% Rank-1, compared with 71.3\% and 78.1\% for visual attention.

\begin{table}[H]
\centering
\caption{Effect of foreground patch weighting in DGE.}
\label{tab:supp_dge_weights}
\footnotesize
\begin{tabular*}{\linewidth}{@{\extracolsep{\fill}}crr@{}}
\toprule
Patch weighting & mAP & Rank-1 \\
\midrule
Uniform & 70.2 & 76.5 \\
Visual attention & 71.3 & 78.1 \\
Mean $\to$ clip & 70.4 & 77.9 \\
Clip $\to$ mean (DGVR) & \textbf{72.1} & \textbf{80.4} \\
\bottomrule
\end{tabular*}
\end{table}

\endgroup

\twocolumn[{
\section{Additional Visualization Analysis}
\label{sec:supp_qualitative}
\begin{minipage}{\textwidth}\centering
\includegraphics[width=\textwidth]{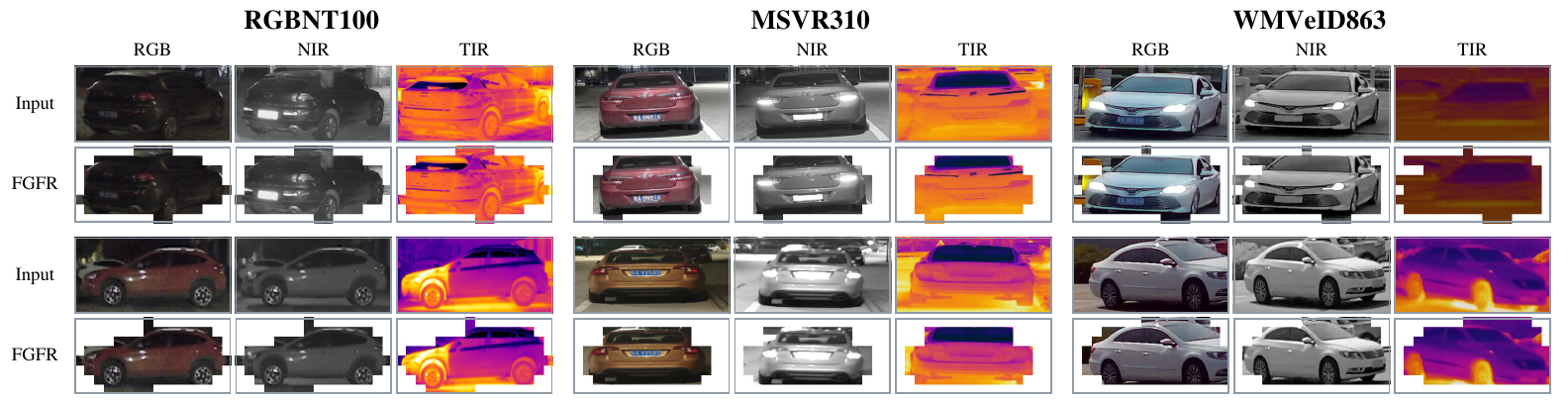}
\captionof{figure}{Foreground localization on RGBNT100, MSVR310, and WMVeID863 (left to right). For each sample, the RGB, NIR, and TIR inputs appear above the corresponding masked images. White regions mark excluded patches.}
\label{fig:supp_foreground}
\end{minipage}\par
\smallskip
\begin{minipage}{\textwidth}\centering
\captionsetup{skip=5pt}
\includegraphics[width=\textwidth]{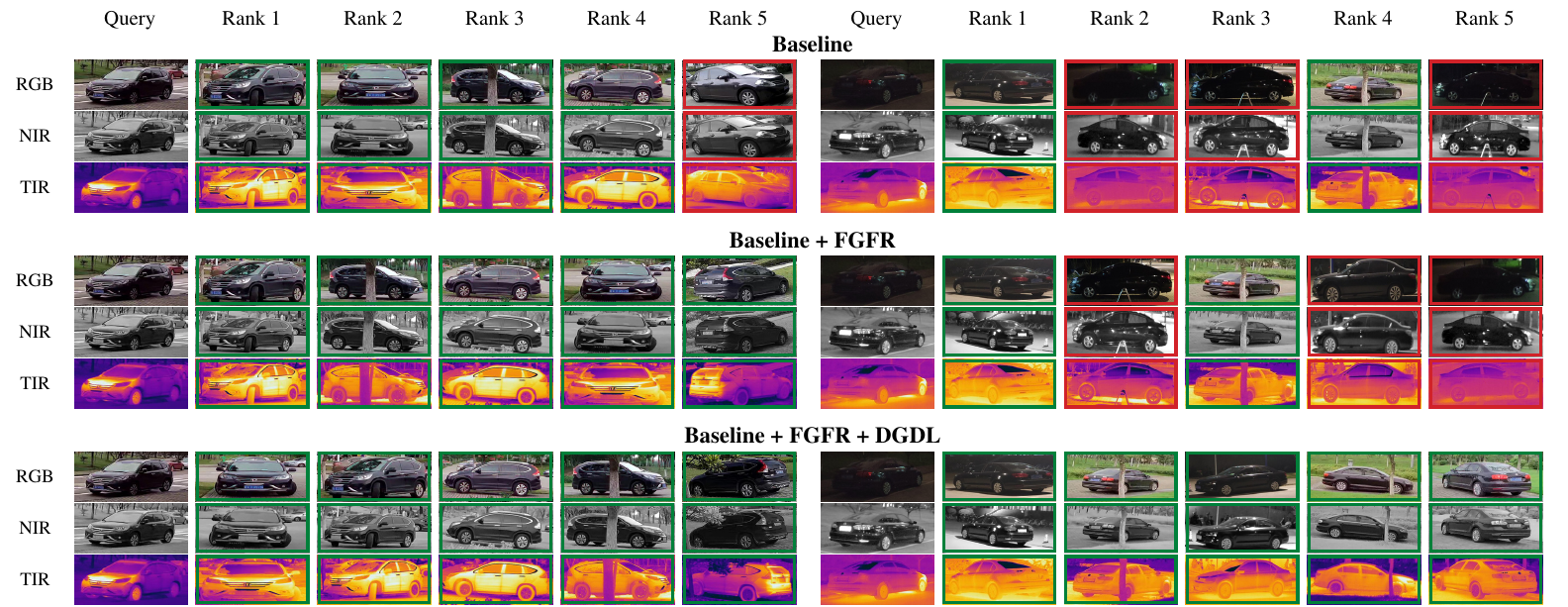}
\captionof{figure}{Top-5 retrieval results for two MSVR310 queries. The left and right panels show different queries. Within each method, the rows show RGB, NIR, and TIR images from top to bottom. Green and red borders indicate correct and incorrect matches, respectively.}
\label{fig:supp_retrieval}
\end{minipage}\par
}]
\noindent\textbf{Foreground Localization.}
Figure~\ref{fig:supp_foreground} presents two foreground localization examples from each of RGBNT100, MSVR310, and WMVeID863. The localized regions retain the main vehicle body while excluding much of the surrounding background across different scenes and viewing conditions. Within each image triplet, SCL applies a shared foreground mask to the RGB, NIR, and TIR modalities, ensuring that the retained patches occupy the same spatial locations. These examples illustrate how foreground localization provides spatially consistent vehicle regions for subsequent feature aggregation and refinement.
\newpage
\noindent\textbf{Effect of the Proposed Modules on Retrieval.}
Figure~\ref{fig:supp_retrieval} compares the top-5 retrieval results of the baseline, the baseline with FGFR, and the complete DGVR on two MSVR310 queries. Gallery samples sharing both the query identity and scene are excluded. The baseline includes several incorrect identities among the retrieved vehicles. Adding FGFR improves the rankings by focusing feature refinement on localized vehicle regions, while incorporating DGDL further improves the retrieval of correct matches. These results demonstrate the effectiveness of our proposed framework in multi-modal vehicle retrieval.
\twocolumn[{

\begin{minipage}{\textwidth}\centering
\includegraphics[width=\textwidth,height=0.73\textheight,keepaspectratio]{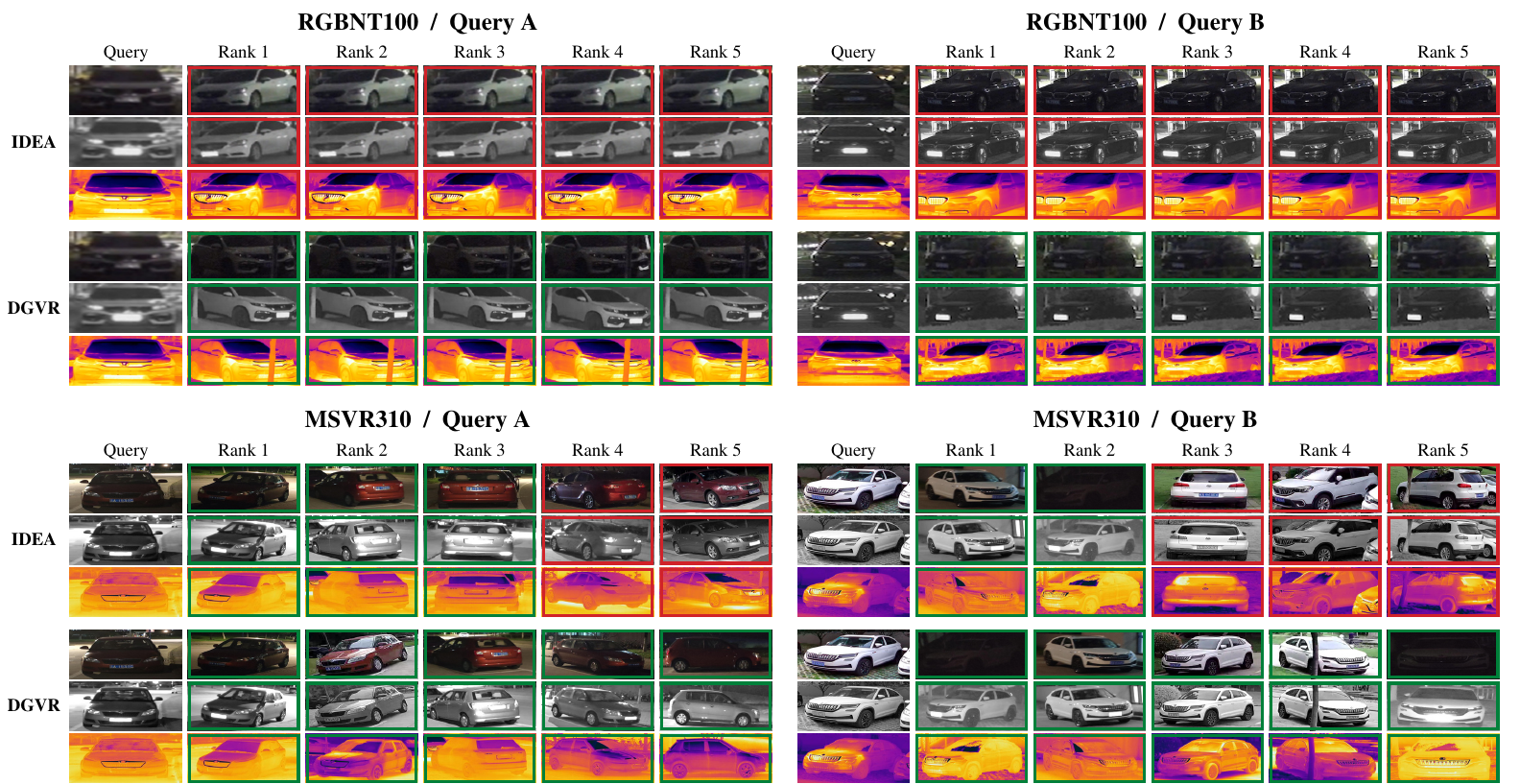}
\captionof{figure}{Top-5 retrieval results for IDEA and DGVR on RGBNT100 and MSVR310. Each dataset includes two queries. Within each method, the rows show RGB, NIR, and TIR images. Green and red borders indicate correct and incorrect matches, respectively.}
\label{fig:supp_retrieval_idea}
\end{minipage}\par
\smallskip
\begin{minipage}{\textwidth}\centering
\includegraphics[width=\textwidth]{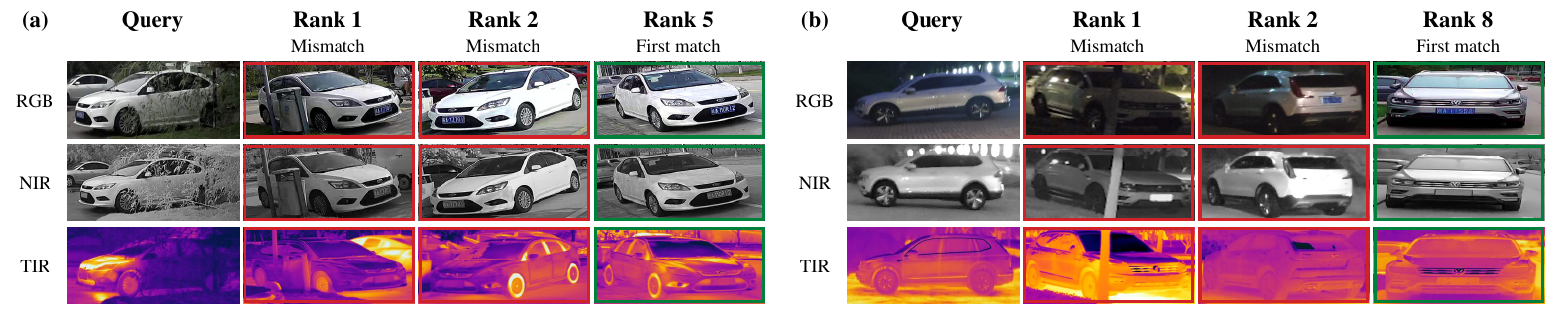}
\captionof{figure}{Two Rank-1 retrieval failures on MSVR310. Each panel shows the query, the two highest-ranked mismatches (red), and the first correct match (green). All three modalities share the same ranking.}
\label{fig:supp_retrieval_failures}
\end{minipage}\par
}]
\noindent\textbf{Retrieval Comparison with IDEA.}
Figure~\ref{fig:supp_retrieval_idea} compares the top-5 retrieval results of IDEA~\cite{wang2025idea} and DGVR for two queries each from RGBNT100 and MSVR310. Both methods are evaluated using the same query and gallery sets. The results demonstrate that DGVR outperforms IDEA on these examples, achieving more accurate vehicle matching. These visualizations further support the effectiveness of our proposed framework in distinguishing vehicles with similar appearances under challenging retrieval conditions.
\newpage
\noindent\textbf{Failure Cases and Limitations.}
Figure~\ref{fig:supp_retrieval_failures} presents two Rank-1 retrieval failures on MSVR310 under challenging environmental conditions. Partial occlusion can obscure distinctive vehicle details, while changes in illumination and viewpoint can alter the appearance of the same vehicle across images. These factors can make visually similar vehicles difficult to distinguish. Future work could further improve robustness under these conditions through occlusion-aware learning and illumination-invariant feature modeling.
\clearpage

%% file: main.bib
@InProceedings{Liu_2016_CVPR,
author = {Liu, Hongye and Tian, Yonghong and Yang, Yaowei and Pang, Lu and Huang, Tiejun},
title = {Deep Relative Distance Learning: Tell the Difference Between Similar Vehicles},
booktitle = {Proceedings of the IEEE Conference on Computer Vision and Pattern Recognition (CVPR)},
month = {June},
year = {2016}
}

@inproceedings{wang2024top,
  title={TOP-ReID: Multi-spectral Object Re-Identification with Token Permutation},
  author={Wang, Yuhao and Liu, Xuehu and Zhang, Pingping and Lu, Hu and Tu, Zhengzheng and Lu, Huchuan},
  booktitle={Proceedings of the AAAI Conference on Artificial Intelligence},
  volume={38},
  number={6},
  pages={5758--5766},
  year={2024}
}

@article{li2026icpl,
  author={Li, Shihao and Li, Chenglong and Zheng, Aihua and Tang, Jin and Luo, Bin},
  journal={IEEE Transactions on Multimedia}, 
  title={ICPL-ReID: Identity-Conditional Prompt Learning for Multi-Spectral Object Re-Identification}, 
  year={2026},
  volume={28},
  number={},
  pages={599-613},
  doi={10.1109/TMM.2025.3623556}
}

@article{zheng2024facenet,
title = {Flare-aware cross-modal enhancement network for multi-spectral vehicle Re-identification},
journal = {Information Fusion},
volume = {116},
pages = {102800},
year = {2025},
issn = {1566-2535},
author = {Aihua Zheng and Zhiqi Ma and Yongqi Sun and Zi Wang and Chenglong Li and Jin Tang},
  doi = {10.1016/j.inffus.2024.102800}
}

@inproceedings{wang2025DeMo,
  title={DeMo: Decoupled Feature-Based Mixture of Experts for Multi-Modal Object Re-Identification},
  author={Wang, Yuhao and Liu, Yang and Zheng, Aihua and Zhang, Pingping},
  booktitle={Proceedings of the AAAI Conference on Artificial Intelligence},
  year={2025}
}

@inproceedings{wang2025idea,
  title={{IDEA}: Inverted Text with Cooperative Deformable Aggregation for Multi-modal Object Re-Identification},
  author={Wang, Yuhao and Lv, Yongfeng and Zhang, Pingping and Lu, Huchuan},
  booktitle={Proceedings of the IEEE/CVF Conference on Computer Vision and Pattern Recognition (CVPR)},
  year={2025},
  pages = {29701--29710}
}

@article{li2026next,
  author = {Li, Shihao and Huang, Huaibo and Duan, Junxian and Zheng, Aihua and Tang, Jin and Ma, Jixin},
  title = {{NEXT}: Multi-Grained Mixture of Experts via Text-Modulation for Multi-Modal Object Re-Identification},
  journal = {IEEE Transactions on Information Forensics and Security},
  volume = {21},
  pages = {8371--8384},
  year = {2026},
  doi = {10.1109/TIFS.2026.3729508},
  url = {https://doi.org/10.1109/TIFS.2026.3729508},
}

@inproceedings{
su2026correspondence,
title={Correspondence Cognitive Learning for Multi-Modal Object Re-Identification},
author={Chao Su and Shuying Li and Ruitao Pu and Dezhong Peng and Zhenwen Ren and Yuan Sun},
booktitle={Forty-third International Conference on Machine Learning},
year={2026},
url={https://openreview.net/forum?id=9RI8vsWsqv}
}

@ARTICLE{4310076,
  author={Otsu, Nobuyuki},
  journal={IEEE Transactions on Systems, Man, and Cybernetics}, 
  title={A Threshold Selection Method from Gray-Level Histograms}, 
  year={1979},
  volume={9},
  number={1},
  pages={62-66},
  doi={10.1109/TSMC.1979.4310076}}

@ARTICLE{10159551,
  author={He, Qiaolin and Lu, Zefeng and Wang, Zihan and Hu, Haifeng},
  journal={IEEE Transactions on Intelligent Transportation Systems}, 
  title={Graph-Based Progressive Fusion Network for Multi-Modality Vehicle Re-Identification}, 
  year={2023},
  volume={24},
  number={11},
  pages={12431-12447},
  doi={10.1109/TITS.2023.3285758}}

@article{xu2026stmi, title={STMI: Segmentation-Guided Token Modulation with Cross-Modal Hypergraph Interaction for Multi-Modal Object Re-Identification}, volume={40}, url={https://ojs.aaai.org/index.php/AAAI/article/view/38125}, DOI={10.1609/aaai.v40i14.38125}, abstractNote={Multi-modal object Re-Identification (ReID) aims to exploit complementary information from different modalities to retrieve specific objects. However, existing methods often rely on hard token filtering or simple fusion strategies, which can lead to the loss of discriminative cues and increased background interference. To address these challenges, we propose STMI, a novel multi-modal learning framework consisting of three key components: (1) Segmentation-Guided Feature Modulation (SFM) module leverages SAM-generated masks to enhance foreground representations and suppress background noise through learnable attention modulation; (2) Semantic Token Reallocation (STR) module employs learnable query tokens and an adaptive reallocation mechanism to extract compact and informative representations without discarding any tokens; (3) Cross-Modal Hypergraph Interaction (CHI) module constructs a unified hypergraph across modalities to capture high-order semantic relationships. Extensive experiments on public benchmarks (i.e., RGBNT201, RGBNT100, and MSVR310) demonstrate the effectiveness and robustness of our proposed STMI framework in multi-modal ReID scenarios.}, number={14}, journal={Proceedings of the AAAI Conference on Artificial Intelligence}, author={Xu, Xingguo and Liu, Zhanyu and Zhou, Weixiang and Gao, Yuansheng and Cao, Junjie and Wang, Yuhao and Luo, Jixiang and Zhang, Dell}, year={2026}, month={Mar.}, pages={11433--11441} }

@ARTICLE{11623400,
  author={Zhou, Weixiang and Zuo, Jiabei and Wang, Yuhao and Wang, Cong and Lu, Huchuan and Su, Zhixun},
  journal={IEEE Transactions on Image Processing}, 
  title={Multi-Modal Object Re-Identification With Prompt-S6 and Semantic-Aware Knowledge Guidance}, 
  year={2026},
  volume={35},
  number={},
  pages={8306-8321},
  doi={10.1109/TIP.2026.3714829}}

@inproceedings{liu2026signal,
  title={Signal: Selective interaction and global-local alignment for multi-modal object re-identification},
  author={Liu, Yangyang and Wang, Yuhao and Zhang, Pingping},
  booktitle={Proceedings of the AAAI Conference on Artificial Intelligence},
  volume={40},
  number={9},
  pages={7359--7367},
  year={2026}
}

@inproceedings{li2020multi,
  title={Multi-spectral vehicle re-identification: A challenge},
  author={Li, Hongchao and Li, Chenglong and Zhu, Xianpeng and Zheng, Aihua and Luo, Bin},
  booktitle={Proceedings of the AAAI Conference on Artificial Intelligence},
  volume={34},
  number={07},
  pages={11345--11353},
  year={2020},
  doi = {10.1609/aaai.v34i07.6796}
}

@inproceedings{li2023clip,
  title={Clip-reid: exploiting vision-language model for image re-identification without concrete text labels},
  author={Li, Siyuan and Sun, Li and Li, Qingli},   
  booktitle={Proceedings of the AAAI conference on artificial intelligence},
  volume={37},
  number={1},
  pages={1405--1413},
  year={2023}
}

@INPROCEEDINGS{luo2019bag,
  author={Luo, Hao and Gu, Youzhi and Liao, Xingyu and Lai, Shenqi and Jiang, Wei},
  booktitle={2019 IEEE/CVF Conference on Computer Vision and Pattern Recognition Workshops (CVPRW)}, 
  title={Bag of Tricks and a Strong Baseline for Deep Person Re-Identification}, 
  year={2019},
  volume={},
  number={},
  pages={1487-1495},
  doi={10.1109/CVPRW.2019.00190}}

@inproceedings{zhou2019omni,
  title={Omni-scale feature learning for person re-identification},
  author={Zhou, Kaiyang and Yang, Yongxin and Cavallaro, Andrea and Xiang, Tao},
  booktitle={2019 IEEE/CVF International Conference on Computer Vision (ICCV)},
  pages={3701--3711},
  year={2019},
  organization={IEEE}
}

@ARTICLE{ye2021deep,
  author={Ye, Mang and Shen, Jianbing and Lin, Gaojie and Xiang, Tao and Shao, Ling and Hoi, Steven C. H.},
  journal={IEEE Transactions on Pattern Analysis and Machine Intelligence}, 
  title={Deep Learning for Person Re-Identification: A Survey and Outlook}, 
  year={2022},
  volume={44},
  number={6},
  pages={2872-2893},
  doi={10.1109/TPAMI.2021.3054775}}

@inproceedings{he2021transreid,
  title={Transreid: Transformer-based object re-identification},
  author={He, Shuting and Luo, Hao and Wang, Pichao and Wang, Fan and Li, Hao and Jiang, Wei},
  booktitle={2021 IEEE/CVF international conference on computer vision (ICCV)},
  pages={14993--15002},
  year={2021},
  organization={IEEE}
}

@inproceedings{zheng2021robust,
  title={Robust multi-modality person re-identification},
  author={Zheng, Aihua and Wang, Zi and Chen, Zihan and Li, Chenglong and Tang, Jin},
  booktitle={Proceedings of the AAAI conference on artificial intelligence},
  volume={35},
  number={4},
  pages={3529--3537},
  year={2021}
}

@inproceedings{wang2022interact,
  title={Interact, embed, and enlarge: Boosting modality-specific representations for multi-modal person re-identification},
  author={Wang, Zi and Li, Chenglong and Zheng, Aihua and He, Ran and Tang, Jin},
  booktitle={Proceedings of the AAAI conference on artificial intelligence},
  volume={36},
  number={3},
  pages={2633--2641},
  year={2022}
}

@inproceedings{li2026peft,
  title={PEFT-BoA: Parameter-Efficient Fine-Tuning with Bag-of-Adapters for Multi-Modal Object Re-identification},
  author={Li, Hongchao and Liu, Guangxing and Wang, Xixi and Liang, Baihe and Luo, YongLong},
  booktitle={Proceedings of the AAAI Conference on Artificial Intelligence},
  volume={40},
  number={8},
  pages={6127--6135},
  year={2026}
}

@article{DCG,
  author  = {Zheng, Aihua and Gao, Ya and Li, Shihao and Li, Chenglong and Tang, Jin},
  title   = {{DCG ReID}: Disentangling Collaboration and Guidance Fusion Representations for Multi-modal Vehicle Re-Identification},
  journal = {IEEE Transactions on Circuits and Systems for Video Technology},
  year    = {2026},
  doi     = {10.1109/TCSVT.2026.3714463}
}

@article{vandermaaten2008tsne,
  author  = {Laurens van der Maaten and Geoffrey Hinton},
  title   = {Visualizing Data using {t-SNE}},
  journal = {Journal of Machine Learning Research},
  year    = {2008},
  volume  = {9},
  number  = {86},
  pages   = {2579--2605},
  url     = {https://jmlr.org/papers/v9/vandermaaten08a.html}
}

@inproceedings{radford2021learning,
  author = {Radford, Alec and Kim, Jong Wook and Hallacy, Chris and Ramesh, Aditya and Goh, Gabriel and Agarwal, Sandhini and Sastry, Girish and Askell, Amanda and Mishkin, Pamela and Clark, Jack and Krueger, Gretchen and Sutskever, Ilya},
  title = {Learning Transferable Visual Models From Natural Language Supervision},
  booktitle = {Proceedings of the 38th International Conference on Machine Learning},
  series = {Proceedings of Machine Learning Research},
  volume = {139},
  pages = {8748--8763},
  year = {2021},
  publisher = {PMLR},
  url = {https://proceedings.mlr.press/v139/radford21a.html},
}

@INPROCEEDINGS{8578777,
  author={Zhouy, Yi and Shao, Ling},
  booktitle={2018 IEEE/CVF Conference on Computer Vision and Pattern Recognition}, 
  title={Viewpoint-Aware Attentive Multi-view Inference for Vehicle Re-identification}, 
  year={2018},
  volume={},
  number={},
  pages={6489-6498},
  doi={10.1109/CVPR.2018.00679}}

@ARTICLE{8653852,
  author={Lou, Yihang and Bai, Yan and Liu, Jun and Wang, Shiqi and Duan, Ling-Yu},
  journal={IEEE Transactions on Image Processing}, 
  title={Embedding Adversarial Learning for Vehicle Re-Identification}, 
  year={2019},
  volume={28},
  number={8},
  pages={3794-3807},
  doi={10.1109/TIP.2019.2902112}}

@ARTICLE{9495181,
  author={Bai, Yan and Liu, Jun and Lou, Yihang and Wang, Ce and Duan, Ling-Yu},
  journal={IEEE Transactions on Pattern Analysis and Machine Intelligence}, 
  title={Disentangled Feature Learning Network and a Comprehensive Benchmark for Vehicle Re-Identification}, 
  year={2022},
  volume={44},
  number={10},
  pages={6854-6871},
  doi={10.1109/TPAMI.2021.3099253}}

@article{Ba2016,
  author = {Ba, Jimmy Lei and Kiros, Jamie Ryan and Hinton, Geoffrey E.},
  title = {Layer Normalization},
  journal = {arXiv preprint arXiv:1607.06450},
  year = {2016},
  eprint = {1607.06450},
  archivePrefix = {arXiv},
  primaryClass = {stat.ML},
  url = {https://arxiv.org/abs/1607.06450}
}

@article{Hermans2017,
  author = {Hermans, Alexander and Beyer, Lucas and Leibe, Bastian},
  title = {In Defense of the Triplet Loss for Person Re-Identification},
  journal = {arXiv preprint arXiv:1703.07737},
  year = {2017},
  eprint = {1703.07737},
  archivePrefix = {arXiv},
  primaryClass = {cs.CV},
  url = {https://arxiv.org/abs/1703.07737}
}

@inproceedings{Szegedy2016,
  author = {Szegedy, Christian and Vanhoucke, Vincent and Ioffe, Sergey and Shlens, Jon and Wojna, Zbigniew},
  title = {Rethinking the Inception Architecture for Computer Vision},
  booktitle = {Proceedings of the IEEE Conference on Computer Vision and Pattern Recognition},
  pages = {2818--2826},
  year = {2016},
  url = {https://openaccess.thecvf.com/content_cvpr_2016/html/Szegedy_Rethinking_the_Inception_CVPR_2016_paper.html}
}

@inproceedings{
dosovitskiy2021an,
title={An Image is Worth 16x16 Words: Transformers for Image Recognition at Scale},
author={Alexey Dosovitskiy and Lucas Beyer and Alexander Kolesnikov and Dirk Weissenborn and Xiaohua Zhai and Thomas Unterthiner and Mostafa Dehghani and Matthias Minderer and Georg Heigold and Sylvain Gelly and Jakob Uszkoreit and Neil Houlsby},
booktitle={International Conference on Learning Representations},
year={2021},
url={https://openreview.net/forum?id=YicbFdNTTy}
}

@article{Zhong_Zheng_Kang_Li_Yang_2020, title={Random Erasing Data Augmentation}, volume={34}, url={https://ojs.aaai.org/index.php/AAAI/article/view/7000}, DOI={10.1609/aaai.v34i07.7000}, abstractNote={&amp;lt;p&amp;gt;In this paper, we introduce Random Erasing, a new data augmentation method for training the convolutional neural network (CNN). In training, Random Erasing randomly selects a rectangle region in an image and erases its pixels with random values. In this process, training images with various levels of occlusion are generated, which reduces the risk of over-fitting and makes the model robust to occlusion. Random Erasing is parameter learning free, easy to implement, and can be integrated with most of the CNN-based recognition models. Albeit simple, Random Erasing is complementary to commonly used data augmentation techniques such as random cropping and flipping, and yields consistent improvement over strong baselines in image classification, object detection and person re-identification. Code is available at: https://github.com/zhunzhong07/Random-Erasing.&amp;lt;/p&amp;gt;}, number={07}, journal={Proceedings of the AAAI Conference on Artificial Intelligence}, author={Zhong, Zhun and Zheng, Liang and Kang, Guoliang and Li, Shaozi and Yang, Yi}, year={2020}, month={Apr.}, pages={13001--13008} }

@article{neverova2015moddrop,
  author = {Neverova, Natalia and Wolf, Christian and Taylor, Graham and Nebout, Florian},
  title = {{ModDrop}: Adaptive Multi-Modal Gesture Recognition},
  journal = {IEEE Transactions on Pattern Analysis and Machine Intelligence},
  volume = {38},
  number = {8},
  pages = {1692--1706},
  year = {2016},
  doi = {10.1109/TPAMI.2015.2461544},
  url = {https://doi.org/10.1109/TPAMI.2015.2461544},
}

@inproceedings{kingma2015adam,
  author    = {Kingma, Diederik P. and Ba, Jimmy},
  title     = {Adam: A Method for Stochastic Optimization},
  booktitle = {International Conference on Learning Representations (ICLR)},
  year      = {2015},
  url       = {https://arxiv.org/abs/1412.6980}
}

@inproceedings{wang2024sclip,
  author = {Wang, Feng and Mei, Jieru and Yuille, Alan},
  title = {{SCLIP}: Rethinking Self-Attention for Dense Vision-Language Inference},
  booktitle = {Computer Vision -- ECCV 2024},
  series = {Lecture Notes in Computer Science},
  volume = {15079},
  pages = {315--332},
  year = {2025},
  publisher = {Springer Nature Switzerland},
  doi = {10.1007/978-3-031-72664-4_18},
  url = {https://doi.org/10.1007/978-3-031-72664-4_18},
}

@inproceedings{NEURIPS2019_bdbca288,
 author = {Paszke, Adam and Gross, Sam and Massa, Francisco and Lerer, Adam and Bradbury, James and Chanan, Gregory and Killeen, Trevor and Lin, Zeming and Gimelshein, Natalia and Antiga, Luca and Desmaison, Alban and Kopf, Andreas and Yang, Edward and DeVito, Zachary and Raison, Martin and Tejani, Alykhan and Chilamkurthy, Sasank and Steiner, Benoit and Fang, Lu and Bai, Junjie and Chintala, Soumith},
 booktitle = {Advances in Neural Information Processing Systems},
 editor = {H. Wallach and H. Larochelle and A. Beygelzimer and F. d\textquotesingle Alch\'{e}-Buc and E. Fox and R. Garnett},
 pages = {},
 publisher = {Curran Associates, Inc.},
 title = {PyTorch: An Imperative Style, High-Performance Deep Learning Library},
 url = {https://proceedings.neurips.cc/paper_files/paper/2019/file/bdbca288fee7f92f2bfa9f7012727740-Paper.pdf},
 volume = {32},
 year = {2019}
}

@inproceedings{DBLP:conf/iclr/LoshchilovH17,
  author       = {Ilya Loshchilov and
                  Frank Hutter},
  title        = {{SGDR:} Stochastic Gradient Descent with Warm Restarts},
  booktitle    = {5th International Conference on Learning Representations, {ICLR} 2017,
                  Toulon, France, April 24-26, 2017, Conference Track Proceedings},
  publisher    = {OpenReview.net},
  year         = {2017},
  url          = {https://openreview.net/forum?id=Skq89Scxx},
  bibsource    = {dblp computer science bibliography, https://dblp.org}
}

@INPROCEEDINGS{7410490,
  author={Zheng, Liang and Shen, Liyue and Tian, Lu and Wang, Shengjin and Wang, Jingdong and Tian, Qi},
  booktitle={2015 IEEE International Conference on Computer Vision (ICCV)}, 
  title={Scalable Person Re-identification: A Benchmark}, 
  year={2015},
  volume={},
  number={},
  pages={1116-1124},
  doi={10.1109/ICCV.2015.133}}

@article{ZHENG2023101901,
title = {Cross-directional consistency network with adaptive layer normalization for multi-spectral vehicle re-identification and a high-quality benchmark},
journal = {Information Fusion},
volume = {100},
pages = {101901},
year = {2023},
issn = {1566-2535},
doi = {10.1016/j.inffus.2023.101901},
url = {https://www.sciencedirect.com/science/article/pii/S1566253523002178},
author = {Aihua Zheng and Xianpeng Zhu and Zhiqi Ma and Chenglong Li and Jin Tang and Jixin Ma}
}

@InProceedings{Jiang_2023_CVPR,
    author    = {Jiang, Ding and Ye, Mang},
    title     = {Cross-Modal Implicit Relation Reasoning and Aligning for Text-to-Image Person Retrieval},
    booktitle = {Proceedings of the IEEE/CVF Conference on Computer Vision and Pattern Recognition (CVPR)},
    month     = {June},
    year      = {2023},
    pages     = {2787-2797}
}

@article{tan2024harnessing,
  title={Harnessing the Power of MLLMs for Transferable Text-to-Image Person ReID},
  author={Wentao Tan and Changxing Ding and Jiayu Jiang and Fei Wang and Yibing Zhan and Dapeng Tao},
  journal={CVPR},
  year={2024},
}

@ARTICLE{11631750,
  author={Zhou, Weixiang and Xu, Xingguo and Wang, Yuhao and Wang, Cong and Yang, Yang and Su, Zhixun and Pan, Jinshan},
  journal={IEEE Transactions on Circuits and Systems for Video Technology}, 
  title={Multi-Modal Object Re-Identification With Dual Semantic Guidance and Global--Local Mutual Modulation}, 
  year={2026},
  volume={36},
  number={11},
  pages={17732-17747},
  doi={10.1109/TCSVT.2026.3718646}}

@inproceedings{lin-2004-rouge,
    title = "{ROUGE}: A Package for Automatic Evaluation of Summaries",
    author = "Lin, Chin-Yew",
    booktitle = "Text Summarization Branches Out",
    month = jul,
    year = "2004",
    address = "Barcelona, Spain",
    publisher = "Association for Computational Linguistics",
    url = "https://aclanthology.org/W04-1013/",
    pages = "74--81"
}

@article{ROUSSEEUW198753,
title = {Silhouettes: A graphical aid to the interpretation and validation of cluster analysis},
journal = {Journal of Computational and Applied Mathematics},
volume = {20},
pages = {53-65},
year = {1987},
issn = {0377-0427},
doi = {10.1016/0377-0427(87)90125-7},
url = {https://www.sciencedirect.com/science/article/pii/0377042787901257},
author = {Peter J. Rousseeuw}
}
